\documentclass[10pt]{article}

\usepackage[preprint]{tmlr}

\usepackage{amsmath,amsfonts,bm}

\def\eqref#1{equation~\ref{#1}}

\def\1{\bm{1}}

\DeclareMathAlphabet{\mathsfit}{\encodingdefault}{\sfdefault}{m}{sl}
\SetMathAlphabet{\mathsfit}{bold}{\encodingdefault}{\sfdefault}{bx}{n}

\usepackage{hyperref}
\usepackage{url}
\hypersetup{colorlinks=true, linkcolor=blue, citecolor=blue, urlcolor=blue}

\usepackage{graphicx}
\usepackage{subcaption}
\usepackage{booktabs}
\usepackage{array}
\usepackage{tabularx}
\usepackage{amssymb}
\usepackage{xcolor}
\usepackage{tcolorbox}
\tcbuselibrary{skins,breakable}
\usepackage{wrapfig}
\usepackage{booktabs}
\usepackage[table]{xcolor}

\usepackage{fontspec}
\usepackage{polyglossia}
\setmainlanguage{english}
\setotherlanguage{nepali}
\newfontfamily\nepalifont{NotoSansDevanagari}[Script=Devanagari, Path=./fonts/, Extension=.ttf, UprightFont=*-Regular, BoldFont=*-Bold]
\newfontfamily\devanagarifont{NotoSansDevanagari}[Script=Devanagari, Path=./fonts/, Extension=.ttf, UprightFont=*-Regular, BoldFont=*-Bold]
\definecolor{gainblue}{RGB}{220,232,250} 

\graphicspath{{IMG/}}

\title{Warnan: Large-Scale Nepali Language Adaptation through Continual Pretraining and Instruction Tuning}

\author{%
  \name Sagar Giri$^{1}$, \
  Haitz S\'aez de Oc\'ariz Borde$^{2,3}$, \
  Saksham Sapkota$^{1}$, \
  Yash Raj Shrestha$^{4}$, \
  Prashnna K Gyawali$^{5}$, \
  Binod Bhattarai$^{6,1}$
  \\[6pt]
  \addr $^{1}$NAAMII, Nepal \quad
  $^{2}$University of Oxford, UK \quad
  $^{3}$University of Cambridge, UK \\
  $^{4}$University of Lausanne, Switzerland \quad
  $^{5}$West Virginia University, USA \quad
  $^{6}$University of Aberdeen, UK%
}

\def\month{MM}  
\def\year{YYYY} 
\def\openreview{\url{https://openreview.net/forum?id=XXXX}} 

\definecolor{engBack}{HTML}{EAF2FB}   
\definecolor{engFrame}{HTML}{2E6DA4} 
\definecolor{nepBack}{HTML}{FCE9F0}  
\definecolor{nepFrame}{HTML}{C2185B}  
\definecolor{pairBack}{HTML}{F3F3F3}   
\definecolor{pairFrame}{HTML}{BDBDBD} 
\definecolor{instBack}{HTML}{F3F3F3}
\definecolor{instFrame}{HTML}{9E9E9E}
\definecolor{userBack}{HTML}{EAF2FB}
\definecolor{userFrame}{HTML}{2E6DA4}
\definecolor{assistantBack}{HTML}{FCE9F0}
\definecolor{assistantFrame}{HTML}{C2185B}

\newtcolorbox{engbox}{%
  enhanced, breakable,
  colback=engBack, colframe=engFrame,
  boxrule=0.6pt, arc=6pt, outer arc=6pt,
  left=8pt, right=8pt, top=3pt, bottom=3pt,
  fonttitle=\bfseries\small, coltitle=white,
  colbacktitle=engFrame,
  title=English,
  attach boxed title to top left={yshift=-2mm, xshift=4mm},
  boxed title style={boxrule=0pt, arc=3pt, colback=engFrame}
}
 
\newtcolorbox{nepbox}{%
  enhanced, breakable,
  colback=nepBack, colframe=nepFrame,
  boxrule=0.6pt, arc=6pt, outer arc=6pt,
  left=8pt, right=8pt, top=3pt, bottom=3pt,
  fonttitle=\bfseries\small, coltitle=white,
  colbacktitle=nepFrame,
  title=Nepali,
  attach boxed title to top left={yshift=-2mm, xshift=4mm},
  boxed title style={boxrule=0pt, arc=3pt, colback=nepFrame}
}

\newtcolorbox{pairbox}{%
  enhanced,
  breakable,
  colback=pairBack,
  colframe=pairFrame,
  boxrule=0.7pt,
  arc=6pt,
  outer arc=6pt,
  left=7pt,
  right=7pt,
  top=4pt,
  bottom=4pt,
}

\newtcolorbox{instructionbox}[1]{%
  enhanced,
  breakable,
  colback=instBack,
  colframe=instFrame,
  boxrule=0.7pt,
  arc=6pt,
  outer arc=6pt,
  left=8pt,
  right=8pt,
  top=4pt,
  bottom=4pt,
  fonttitle=\bfseries\small,
  coltitle=white,
  colbacktitle=instFrame,
  title=#1,
  attach boxed title to top left={
    yshift=-2mm,
    xshift=4mm
  },
  boxed title style={
    boxrule=0pt,
    arc=3pt,
    colback=instFrame
  }
}

\newtcolorbox{userbox}{%
  enhanced,
  breakable,
  colback=userBack,
  colframe=userFrame,
  boxrule=0.5pt,
  arc=4pt,
  left=7pt,
  right=7pt,
  top=5pt,
  bottom=5pt,
  fontupper=\small,
}

\newtcolorbox{assistantbox}{%
  enhanced,
  breakable,
  colback=assistantBack,
  colframe=assistantFrame,
  boxrule=0.5pt,
  arc=4pt,
  left=7pt,
  right=7pt,
  top=5pt,
  bottom=5pt,
  fontupper=\small,
}

\newcommand{\nepaliinstruction}[3]{%
  \begin{instructionbox}{#1}

    \textbf{User}

    \begin{userbox}
      \begin{nepali}#2\end{nepali}
    \end{userbox}

    \vspace{4pt}

    \textbf{Warnan}

    \begin{assistantbox}
      \begin{nepali}#3\end{nepali}
    \end{assistantbox}

  \end{instructionbox}

  \vspace{10pt}
}

\begin{document}

\maketitle

\begin{abstract}
Despite their multilingual capabilities, large language models (LLMs) continue to underperform on low-resource languages such as Nepali, which is spoken by over 30 million people. In this work, we investigate the effectiveness of large-scale parameter-efficient continual pretraining (CPT) for low-resource language adaptation. We introduce Warnan, a family of Nepali-adapted LLMs comprising Warnan-Lite (12B) and Warnan-Large (31B). We construct a deduplicated corpus of 12.14B Nepali tokens and select Gemma 4 as our base model family following a comparative tokenizer analysis. We perform LoRA-based CPT followed by supervised instruction tuning on 120K samples spanning question answering, summarization, and English-to-Nepali translation. At both model scales, CPT reduces held-out Nepali bits-per-byte by approximately 31\%, improves Nepali Global-MMLU accuracy by 2.3 percentage points and NeCCo accuracy by 2.5–3.5 percentage points, while reducing English MMLU accuracy by less than one percentage point. Both instruction-tuned models outperform their official Gemma 4 counterparts in chrF++ and LLM-based evaluation scores across all three tasks. Controlled ablations establish the contribution of CPT to downstream performance and characterize the effect of LoRA rank. A human preference study involving 20 native Nepali speakers further supports these findings, with Warnan-Large preferred in 418 of 600 judgments across 30 questions. Finally, FP8 and INT4 quantization reduce checkpoint size by up to 3.3× with limited degradation in downstream performance. Our results demonstrate the effectiveness of large-scale parameter-efficient continual pretraining for improving low-resource language capabilities while largely preserving existing English knowledge as measured by MMLU.

\textbf{Website:} \href{https://bhattarailabs.org/llm}{bhattarailabs.org/llm}
\end{abstract}

\section{Introduction}
\label{sec:intro}

Modern large language models (LLMs) can generate text in many languages, but often
perform worse in low-resource languages than in high-resource languages such as English
and Chinese~\citep{deocarizborde2025sovereign}. Limited training data and vocabulary
coverage remain major barriers to multilingual adaptation~\citep{nag-etal-2025-efficient}.
We focus on Nepali, spoken by over 30 million people, primarily written in
the Devanagari script, and remains underrepresented in NLP
research~\citep{timilsina2022nepberta}. High quality instruction tuning data is scarce,
and web sourced text is often noisy, informal, and imbalanced across domains. These
gaps are reflected in recent benchmarks: IndicParam reports substantial limitations of
current LLMs on low- and extremely low-resource Indic languages, including
Nepali~\citep{maheshwari2025indicparam}, and Indic-QA finds weak question-answering
performance even for instruction tuned multilingual models~\citep{singh2024indicqa}.

Continual pretraining (CPT) adapts a pretrained LLM to a new language by leveraging
its existing knowledge. Effective CPT, however, requires careful data selection
and substantial compute~\citep{nag-etal-2025-efficient}, and risks catastrophic
forgetting of previously acquired capabilities~\citep{k-etal-2026-continual}. In this
work, we present \emph{Warnan} ({\nepalifont वर्णन}, Nepali for ``description''), a
family of Nepali adapted LLMs built on Gemma4~\citep{gemma4}. We assemble a
12.14B token Nepali corpus, select the base model through a tokenizer analysis, and
apply LoRA-based CPT~\citep{hu2022lora} to Gemma~4 12B and 31B, yielding
Warnan-Lite-Base and Warnan-Large-Base. We then instruction-tune these models on a
120K-sample multi-task dataset for question answering, summarization, and
English-to-Nepali translation, yielding Warnan-Lite and Warnan-Large.

Our main contributions are as follows:
\begin{itemize}
    \item We construct a deduplicated 12.14B-token Nepali pretraining
    corpus from public and in-house sources, and a 120K-sample multi-task
    instruction-tuning dataset for question answering, summarization, and
    English-to-Nepali translation.

    \item We adapt Gemma~4 (12B and 31B) to Nepali with
    LoRA-based CPT, reducing held-out bits-per-byte by 31\% relative to the base models,
    improving Nepali knowledge and cultural
    reasoning on Global-MMLU~\citep{singh2025globalmmlu} and
    NeCCo~\citep{shrestha2026necco}, and showing minimal catastrophic forgetting on
    English MMLU~\citep{hendrycks2021mmlu}.

    \item We instruction-tune the adapted models and
    evaluate them with reference-based metrics and an LLM judge. An ablation shows that CPT
    improves downstream instruction-following performance, and we study the effect of
    the LoRA rank ($r \in \{32, 64, 128\}$).

    \item We quantize the models with dynamic FP8 and
    GPTQ INT4~\citep{frantar2023gptq}, retaining performance while reducing weight memory by up to 3.3$\times$, enabling deployment on a
    single GPU.
    \item We release the source code and models publicly to support reproducibility and facilitate further research on Nepali language models.
\end{itemize}

\section{Related Work}
\label{sec:related_work}

\citet{timilsina2022nepberta} introduced NepBERTa, an encoder-only Nepali language model pretrained on roughly 0.8 billion words from 36 Nepali news sources; as a masked language model, however, it is not directly suited to open-ended generation. \citet{nepaligpt2025} proposed NepaliGPT, a generative decoder-only model for Nepali pretrained from scratch as a GPT-2-style causal language model with a custom Nepali BPE tokenizer and corpus. Rather than training from scratch, \citet{duwal2024domain} continue pretraining Llama~3~8B~\citep{grattafiori2024llama3} on synthetic Nepali data with 4-bit QLoRA~\citep{dettmers2023qlora} under the domain-adaptive pretraining (DAPT) paradigm~\citep{gururangan2020dont}. They report that few-shot gains at evaluation time are substantially larger for the adapted model (up to 19.29\%) than for the base model (4.98\%), suggesting latent Nepali knowledge that standard evaluation does not fully surface. Continual pretraining followed by instruction tuning is a common approach to adapting English-centric LLMs to new languages, including Chinese~\citep{cui2023chinesellama}, Hindi~\citep{gala2024airavata}, and Tajik~\citep{liashkov2026sorolightweightfoundationmodel}. \citet{nag-etal-2025-efficient} study how to make such continual pretraining efficient for low-resource languages, and \citet{k-etal-2026-continual} analyze the resulting trade-off with catastrophic forgetting. Parameter-efficient adaptation with LoRA~\citep{hu2022lora} reduces this cost, and has been found to forget less of the source-domain capabilities than full fine-tuning~\citep{biderman2024lora}.
Subword tokenizers trained on English-dominated corpora fragment non-Latin scripts into many more tokens, which increases inference cost and has been linked to weaker downstream performance~\citep{rust2021good,petrov2023language,ahia2023all,ali2024tokenizer}. Our work combines these directions at a larger scale for Nepali: a 12.14B-token  corpus, a tokenizer-driven choice of base model, LoRA-based continual pretraining of 12B and 31B models, and a joint evaluation of Nepali gains and English forgetting.

\section{Data Collection}
\label{sec:data}

We assemble a Nepali corpus from 11 sources, which we group into four
families: (i)~news corpora, (ii)~general web crawls, (iii)~AI4Bharat Sangraha, and (iv)~our own collections covering legal, spoken, literary, educational and translated
science material. Table~\ref{tab:nepali-groups} summarizes the composition
before deduplication. All token counts are computed with the Gemma tokenizer.
Per-source sizes and domain notes are provided in
Appendix~\ref{app:nepali-data}. All sources are first cleaned with a standard pipeline
(Appendix~\ref{app:data-processing}). Since our sources overlap considerably (the same articles are frequently
re-crawled or redistributed across multiple corpora), we then apply exact, sentence-level deduplication based on SHA-1 hashing~\citep{nist2015fips180}. Each
sentence is mapped to a SHA-1 digest, and sentences with identical digests
are treated as duplicates. Deduplication reduces the aggregated corpus from \textbf{18.52B} to
\textbf{12.14B tokens} (a \textbf{$\sim$34.5\%} reduction), reflecting the
substantial cross-source overlap. From the deduplicated corpus, we hold out contiguous
document blocks drawn from multiple sources and domains, approximately 2M words for
validation and 2M words for testing; both sets are excluded from training
(Appendix~\ref{app:data-processing}).

\begin{table}[!htbp]
\caption{Composition of the Nepali corpus by source family, before deduplication
(Gemma tokenizer). Per-source details are in Table~\ref{tab:nepali-sources-full}.}
\label{tab:nepali-groups}
\begin{center}
\begin{tabular}{llrr}
\toprule
\textbf{Source family} & \textbf{Dominant domain / register} & \textbf{Tokens (B)} & \textbf{Share} \\
\midrule
News corpora        & News, Current affairs               & 5.63  & 30.4\% \\
General web crawls  & Mixed, unlabeled web text           & 3.03  & 16.3\% \\
Sangraha (Nepali)   & Translated Encyclopedic             & 4.94  & 26.7\% \\
Our collections     & Legal, Spoken, Literary, Educational, Science & 4.93  & 26.6\% \\
\midrule
\textbf{Total (Before Deduplication)} &                           & \textbf{18.52} & 100\% \\
\textbf{Total (After Deduplication)}  &                           & \textbf{12.14} & -- \\
\bottomrule
\end{tabular}
\end{center}
\end{table}

To enable conversational instruction following and task-specific generation,
we construct a multi-task Nepali instruction-tuning (IT) dataset of
\textbf{120K training samples} spanning three tasks: question answering (QA),
English-to-Nepali translation, and summarization. The data are curated from
publicly available Nepali resources, including \citet{himalaya_sft},
\citet{jangedoo_qa}, and \citet{gyawali_summary}.
Because these resources differ widely in size and response quality, we curate
the collected data into a consistent multi-task SFT corpus containing
\textbf{40K training samples per task}, plus disjoint
\textbf{3K validation} and \textbf{3K test} samples per task, randomly sampled
so that each source appears in the same proportion as in the training split. Representative examples for each
task are shown in Appendix~\ref{app:IT-examples}.

\section{Base Model Selection}
\label{sec:model-selection}

\subsection{Background on the Devanagari Script}
\label{sec:devanagari-background}

Nepali is an Indo-Aryan language written in Devanagari, the script also used for
Hindi and Sanskrit~\citep{unicode2022standard,daniels1996worlds}. Devanagari is an
\emph{abugida}: each consonant carries an inherent vowel, and other vowels are written
as \emph{vowel signs} (m\=atr\=a) attached to the consonant rather than as separate
letters~\citep{daniels1996worlds}. Consonants can also combine into \emph{conjuncts}
through the halant ({\nepalifont ्}, \texttt{U+094D}), e.g.\ {\nepalifont क्} +
{\nepalifont ष} $\rightarrow$ {\nepalifont क्ष}, whose shape bears little resemblance
to its components. As a result, a single perceived character is often a sequence of
several Unicode code points, each occupying three bytes in
UTF-8, compared with one byte for a Latin letter (Table~\ref{tab:devanagari-composition}).

\begin{table}[!htbp]
    \centering
    \caption{Composition of Devanagari characters
    (code points from the Unicode Devanagari block~\citep{unicode2022standard}).}
    \label{tab:devanagari-composition}
    \begin{tabular}{@{}llcc@{}}
        \toprule
        Form & Components & Code points & UTF-8 bytes \\
        \midrule
        {\nepalifont क}   & {\nepalifont क}                                   & \texttt{U+0915}                & 3 \\
        {\nepalifont का}  & {\nepalifont क} + {\nepalifont ा}                 & \texttt{U+0915 U+093E}         & 6 \\
        {\nepalifont की}  & {\nepalifont क} + {\nepalifont ी}                 & \texttt{U+0915 U+0940}         & 6 \\
        {\nepalifont क्ष} & {\nepalifont क} + {\nepalifont ्} + {\nepalifont ष} & \texttt{U+0915 U+094D U+0937} & 9 \\
        \bottomrule
    \end{tabular}
\end{table}

Subword tokenizers~\citep{sennrich2016neural} trained on English-dominated corpora
handle this structure inconsistently~\citep{rust2021good,petrov2023language,ahia2023all}:
a tokenizer may represent a whole syllable or word as one token, split it into its
code points, or fall back to individual UTF-8 bytes~\citep{wang2020neural}. Because
each code point spans three bytes, byte fallback multiplies the token count for the
same text, increasing sequence length and compute cost~\citep{petrov2023language,ahia2023all}.
This motivates the tokenizer analysis used to select our base model
(Section~\ref{sec:tokenizer}), and it is also why we compare models with
bits-per-byte rather than per-token perplexity (Section~\ref{sec:heldout}).

\subsection{Tokenizer Analysis}
\label{sec:tokenizer}

\begin{wraptable}{R}{0.42\textwidth}
\centering
\caption{Tokenizer fertility (tokens per word, lower is better) and characters per
token (higher is better) on 2M whitespace delimited Nepali words.}
\label{tab:model-selection}
\begin{tabular}{lcc}
\toprule
\textbf{Tokenizer} & \textbf{Fertility $\downarrow$} & \textbf{Char/Token $\uparrow$} \\
\midrule
Gemma   & \textbf{2.52} & \textbf{2.59} \\
Qwen    & 5.63 & 1.16 \\
Llama   & 3.75 & 1.74 \\
Mistral & 6.97 & 0.93 \\
GPT     & 10.49 & 0.62 \\
Apertus & 3.38 & 1.93 \\
\bottomrule
\end{tabular}
\end{wraptable}

To select a base model for Nepali CPT, we first compare how
efficiently candidate tokenizers represent Nepali text, using \emph{fertility}, the
average number of tokens per whitespace-delimited word~\citep{rust2021good}. Lower fertility means that a word is
split into fewer pieces, so each token covers a larger and more meaningful unit, such
as a whole word or morpheme, instead of isolated characters or byte fragments
(Section~\ref{sec:devanagari-background}). This has three practical benefits. First,
the model sees more text within a fixed context window. Second, training and
inference cost less for the same amount of text~\citep{petrov2023language,ahia2023all}.
Third, fertility has been shown to correlate with downstream performance, with
over-fragmenting tokenizers yielding weaker models in the affected
languages~\citep{rust2021good,ali2024tokenizer}. We compute fertility for six tokenizers (Gemma~\citep{gemma4},
Qwen~\citep{yang2025qwen3}, Llama~\citep{grattafiori2024llama3},
Mistral~\citep{jiang2023mistral}, GPT-2~\citep{radford2019language}, and Apertus~\citep{apertus2025}) on 2M
whitespace-delimited Nepali words sampled from our corpus (Section~\ref{sec:data});
Table~\ref{tab:model-selection} reports the results.

\begin{figure}[!htbp]
    \centering
    \includegraphics[width=\linewidth]{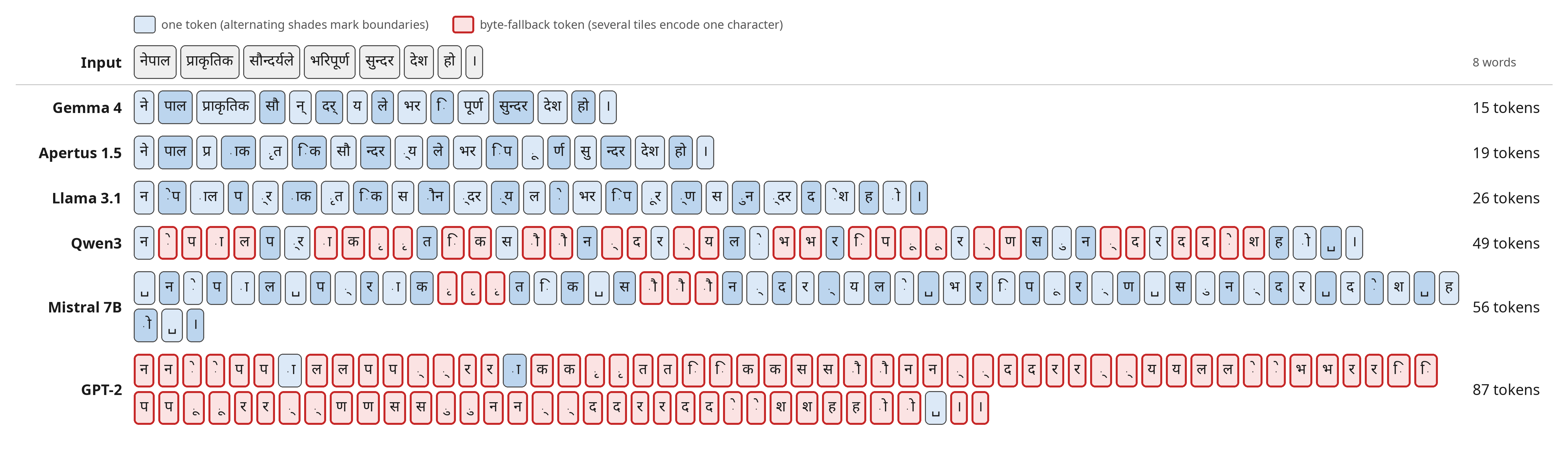}
    \caption{Tokenization of the same Nepali sentence by different tokenizers.}
    \label{fig:tokenizer-comparison}
\end{figure}

Gemma has the lowest fertility (2.52 tokens per word), corresponding to 2.59
characters per token, and thus represents Nepali most compactly; GPT-2, at the other
extreme, needs more than four times as many tokens for the same text.
Figure~\ref{fig:tokenizer-comparison} illustrates this on an example sentence. We
therefore select the Gemma family as the base for Nepali continual pretraining. This
choice is also supported by our later evaluation: among the open-weight models we
compare, the Gemma~4 base models are already the strongest on Global-MMLU (Nepali) and
NeCCo (Section~\ref{sec:evaluation}).

\section{Training Setup}
\label{sec:training}

Warnan is trained in two stages: continual pretraining (CPT) of Gemma~4 on the Nepali
corpus, followed by supervised instruction tuning on the
multi-task dataset (Section~\ref{sec:data}). Both stages use low-rank adaptation
(LoRA)~\citep{hu2022lora}, which learns a rank-$r$ update $\Delta W = BA$ to each frozen
weight matrix, scaled by $\alpha / r$, and makes adapting 12B and
31B models feasible within our compute budget. In both stages, LoRA is applied to all
linear projections of every transformer block: the query, key, value and output
projections of self-attention and the gate, up and down projections of the
feed-forward network.

\subsection{Continual Pretraining}
\label{sec:continual-pretraining}

\begin{figure}[!htbp]
    \centering
    \begin{subfigure}[b]{0.48\linewidth}
        \centering
        \includegraphics[width=\linewidth]{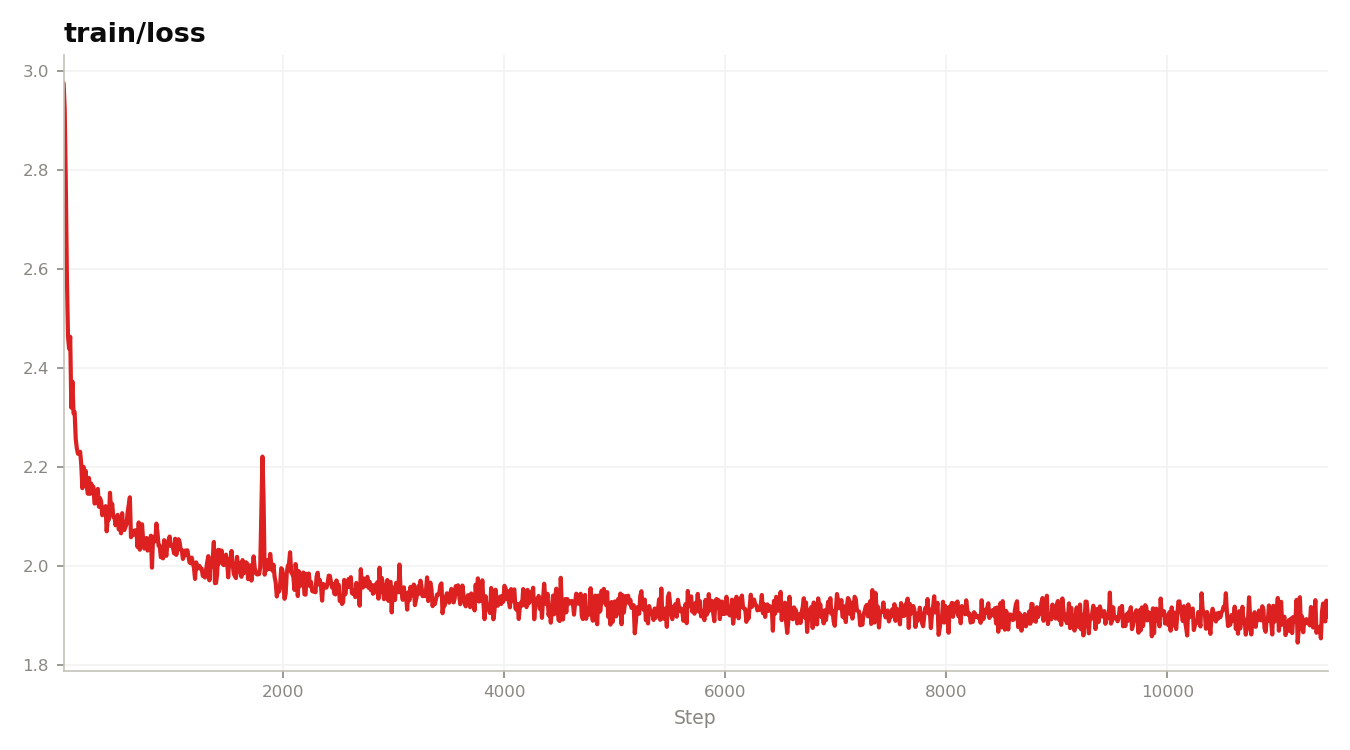}
        \caption{Training loss, 12B.}
        \label{fig:loss_12B}
    \end{subfigure}
    \hfill
    \begin{subfigure}[b]{0.48\linewidth}
        \centering
        \includegraphics[width=\linewidth]{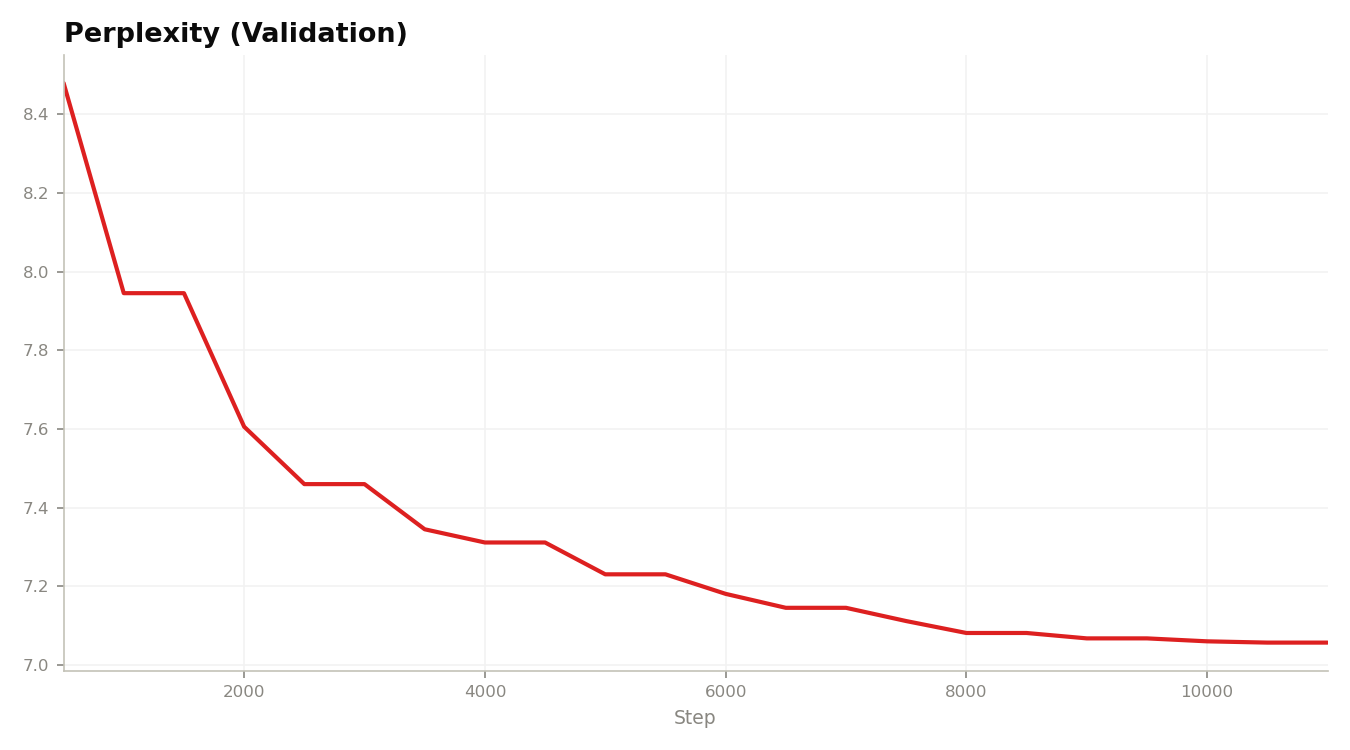}
        \caption{Validation perplexity, 12B.}
        \label{fig:eval_loss_12B}
    \end{subfigure}

    \vspace{4pt}
    \begin{subfigure}[b]{0.48\linewidth}
        \centering
        \includegraphics[width=\linewidth]{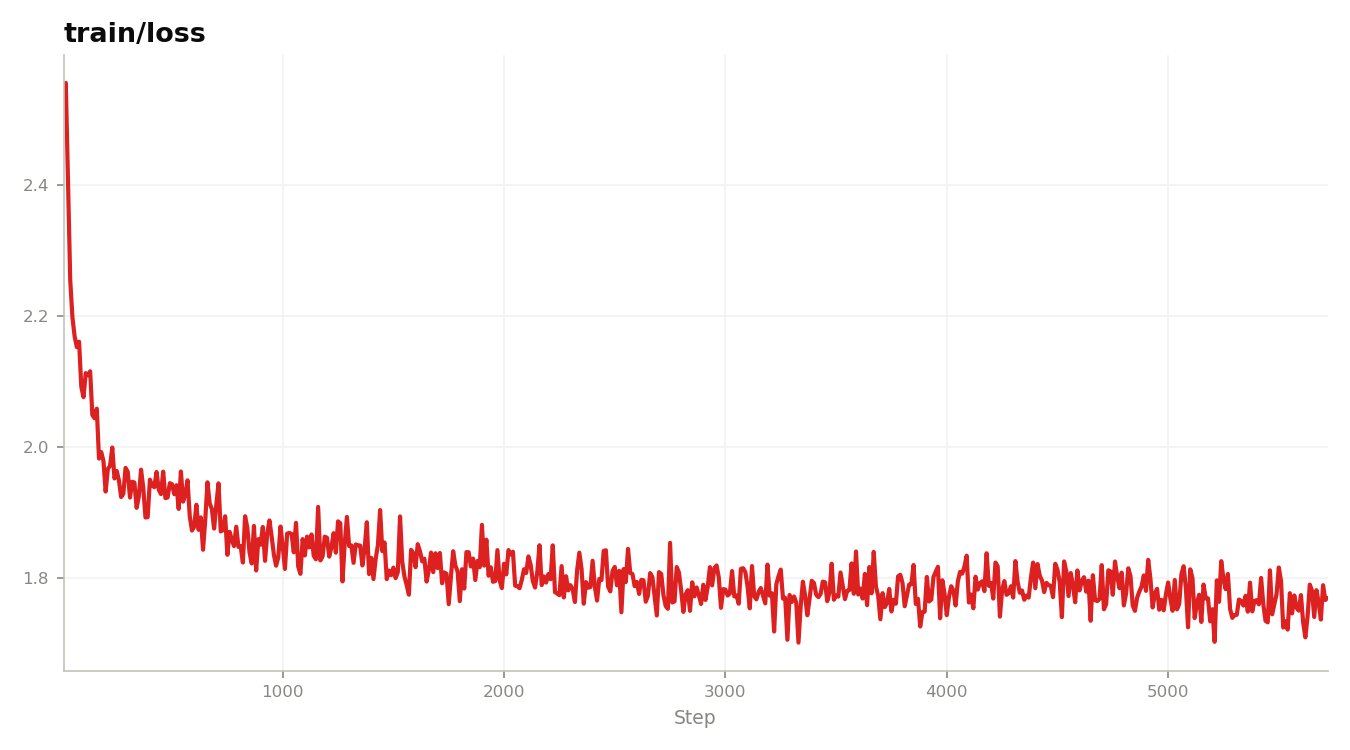}
        \caption{Training loss, 31B.}
        \label{fig:loss_31B}
    \end{subfigure}
    \hfill
    \begin{subfigure}[b]{0.48\linewidth}
        \centering
        \includegraphics[width=\linewidth]{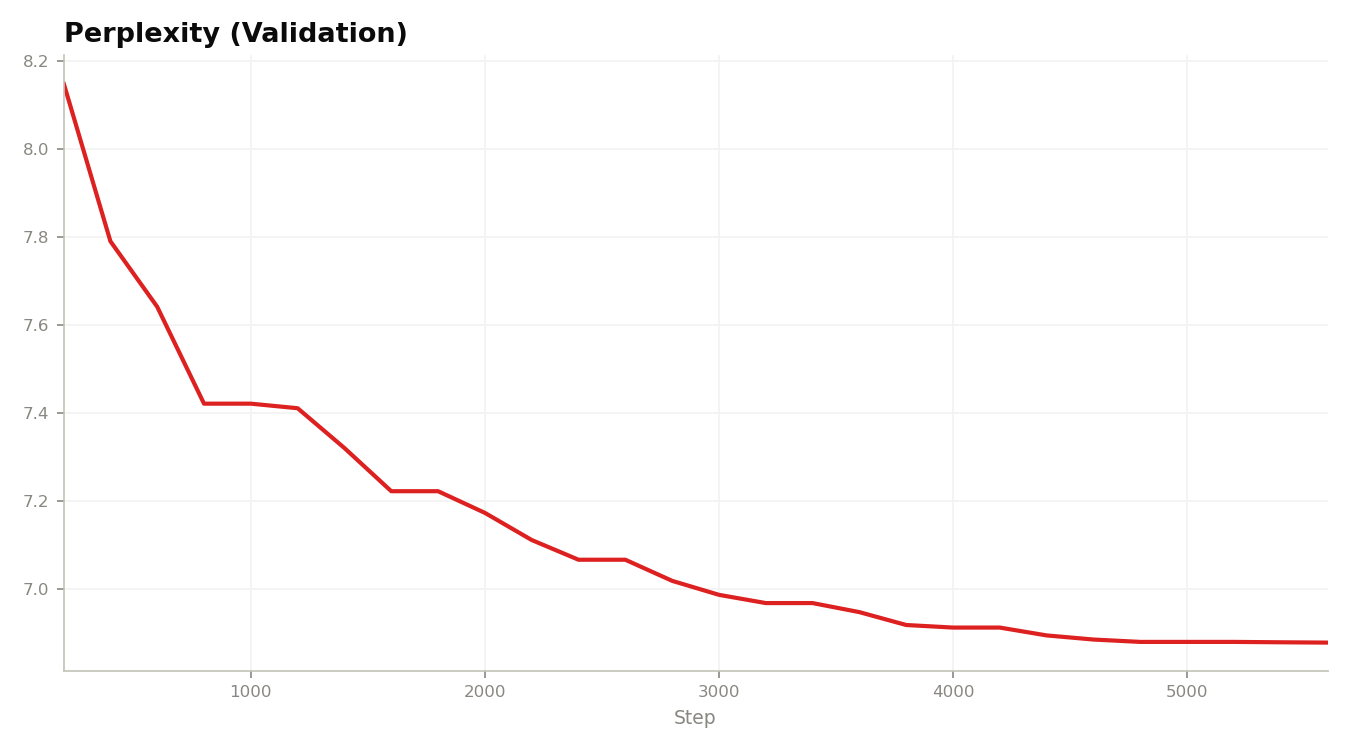}
        \caption{Validation perplexity, 31B.}
        \label{fig:eval_loss_31B}
    \end{subfigure}
    \caption{Continual pretraining of Warnan-Lite-Base (12B, top) and Warnan-Large-Base
    (31B, bottom): training loss and validation perplexity.}
    \label{fig:cpt_curves}
\end{figure}

We continue pretraining Gemma-4-12B and Gemma-4-31B with the causal language-modeling
objective on the 12.14B-token corpus for one epoch, using sequences of 2048
tokens, which yields Warnan-Lite-Base (12B) and Warnan-Large-Base (31B); the full
configuration is listed in Table~\ref{tab:hyperparams_CPT}. We use $r{=}32$ for the 12B
model and $r{=}64$ for the 31B model, scaling the adapter capacity with model size, and
set $\alpha = r$ in both cases. Following common practice, the larger model uses a lower peak learning
rate ($5\times10^{-5}$ versus $7\times10^{-5}$); both use a cosine schedule, with a global batch of 512 sequences (about 1.05M tokens per step) for the 12B model and 1024 sequences (about 2.1M tokens per step) for the 31B model, corresponding to roughly 11.6K and 5.8K optimization steps, respectively. Training ran
on a multi-node cluster of NVIDIA GH200 GPUs (four per node, 96\,GB HBM each) with
data parallel training and NCCL for inter-GPU communication. The 12B model was trained on 16 GPUs for 80\,h (about 1.3K
GPU hours) and the 31B model on 64 GPUs for 66\,h (about 4.2K GPU hours). As shown in Figure~\ref{fig:cpt_curves}, training loss decreases
steadily and validation perplexity improves throughout the epoch for both models, with
no sign of overfitting; per-layer gradient norms of the 31B run are analyzed in
Appendix~\ref{app:gradients_eval}.

\begin{table}[!htbp]
\caption{Configuration for continual pretraining.}
\label{tab:hyperparams_CPT}
\begin{center}
\begin{tabular}{lll}
\toprule
\textbf{Parameter} & \textbf{Warnan-Lite-Base (12B)} & \textbf{Warnan-Large-Base (31B)} \\
\midrule
Starting model               & Gemma-4-12B          & Gemma-4-31B \\
Max sequence length          & 2048 tokens          & 2048 tokens \\
Learning rate                & $7\times10^{-5}$     & $5\times10^{-5}$ \\
LR scheduler / warmup ratio  & Cosine / 0.01        & Cosine / 0.01 \\
Weight decay                 & 0.01                 & 0.01 \\
Adam $\beta_1$, $\beta_2$    & 0.9, 0.95            & 0.9, 0.95 \\
Global batch size            & 512                 & 1024 \\
Batch size per GPU           & 4                    & 1 \\
Gradient accumulation steps  & 8                   & 16 \\
LoRA rank / $\alpha$ / dropout & 32 / 32 / 0.1    & 64 / 64 / 0.1 \\
Precision                    & BF16                 & BF16 \\
Epochs                       & 1                    & 1 \\
Hardware                     & 16$\times$GH200      & 64$\times$GH200 \\
Training time (GPU-hours)    & 80h 10m ($\approx$1.3K) & 66h 5m ($\approx$4.2K) \\
\bottomrule
\end{tabular}
\end{center}
\end{table}

\subsection{Instruction Tuning}
\label{sec:sft}

Instruction tuning turns the base models into Nepali assistants, Warnan-Lite (12B) and
Warnan-Large (31B), using the 120K-sample multi-task dataset; the full configuration is
listed in Table~\ref{tab:hyperparams_IF}. For each run, the CPT adapter is first merged
into the Gemma~4 weights to obtain a standard dense checkpoint, on top of which a new
LoRA adapter is trained, while the token embeddings and the language modeling head are
fully fine-tuned. Because the appropriate adapter capacity for instruction tuning on a
dataset several orders of magnitude smaller than the CPT corpus is not known a priori,
we sweep the LoRA rank, training Warnan-Lite with $r \in \{32, 64, 128\}$ and Warnan-Large with
$r \in \{32, 64\}$. We set $\alpha = r$ in all runs, which fixes the scaling factor at
$\alpha / r = 1$ so that differences between ranks are not confounded by a changing
update scale. To limit
forgetting~\citep{kirkpatrick2017overcoming} of the Nepali knowledge acquired during CPT,
we use lower learning rates than in CPT ($3\times10^{-5}$ for 12B and $1\times10^{-5}$
for 31B) and a global batch size of 4, training Warnan-Lite for three epochs and
Warnan-Large for two. For each run, we select the checkpoint with the lowest validation
perplexity. Training and validation curves for all ranks are shown in
Figure~\ref{fig:training-curves} (Appendix~\ref{sec:training-dynamics}), and the
downstream results of all ranks are given in Appendix~\ref{app:it-ranks}.

\begin{table}[t]
\caption{Configuration for instruction tuning.}
\label{tab:hyperparams_IF}
\begin{center}
\begin{tabular}{lll}
\toprule
\textbf{Parameter} & \textbf{Warnan-Lite (12B)} & \textbf{Warnan-Large (31B)} \\
\midrule
Starting model               & Warnan-Lite-Base     & Warnan-Large-Base \\
Max sequence length          & 2048 tokens          & 2048 tokens \\
Learning rate                & $3\times10^{-5}$     & $1\times10^{-5}$ \\
LR scheduler / warmup ratio  & Cosine / 0.07        & Cosine / 0.01 \\
Weight decay                 & 0.01                 & 0.01 \\
Adam $\beta_1$, $\beta_2$    & 0.9, 0.95            & 0.9, 0.95 \\
Global batch size            & 4                    & 4 \\
Batch size per GPU           & 2                    & 1 \\
Gradient accumulation steps  & 2                    & 4 \\
LoRA rank ($\alpha = r$)     & 32, 64, 128          & 32, 64 \\
LoRA dropout                 & 0.1                  & 0.1 \\
Fully trained modules        & Embeddings, LM head  & Embeddings, LM head \\
Precision                    & BF16                 & BF16 \\
Epochs                       & 3                    & 2 \\
Hardware                     & 1$\times$GH200       & 1$\times$GH200 \\
\bottomrule
\end{tabular}
\end{center}
\end{table}

\section{Evaluation of Continually Pretrained Models}
\label{sec:evaluation}

We evaluate the continually pretrained models, Warnan-Lite-Base (12B) and
Warnan-Large-Base (31B), against their Gemma~4
base models and against open-weight models of comparable or smaller size:
Llama-3.1-8B~\citep{grattafiori2024llama3}, Qwen3-8B~\citep{yang2025qwen3},
Qwen3.5 (9B and 27B)~\citep{qwen35}, Mistral-7B~\citep{jiang2023mistral}, and
Apertus-v1.5-8B~\citep{apertus2025,apertus2026v15}. We first measure Nepali language modeling
on held-out text (Section~\ref{sec:heldout}), then Nepali knowledge and
cultural reasoning on Global-MMLU and NeCCo (Sections~\ref{sec:mmlu_eval}
and~\ref{sec:necco-eval}), and finally catastrophic forgetting on English MMLU
(Section~\ref{sec:mmlu_evaluation}).

\subsection{Held-Out Nepali Language Modeling}
\label{sec:heldout}

We evaluate on the held-out test portion of the corpus (Section~\ref{sec:data}),
which is drawn from multiple sources and covers
diverse knowledge domains. Table~\ref{tab:eval-results} compares the Warnan
models with their base counterparts and with other open-weight models. We
report perplexity (PPL) and bits-per-byte (BPB); the token count of each model is
given under its own tokenizer.

\begin{table}[!htbp]
\caption{Held-out evaluation results across models. PPL: perplexity (comparable only
between models that share a tokenizer); BPB: bits-per-byte (comparable across all
models). Best BPB in \textbf{bold}.}
\label{tab:eval-results}
\begin{center}
\begin{tabular}{lccc}
\toprule
\textbf{Model} & \textbf{PPL $\downarrow$ } & \textbf{BPB $\downarrow$} & \textbf{Tokens} \\
\midrule
Warnan-Large-Base & \textbf{3.9823} & \textbf{0.2324} & 7,019,527  \\
Gemma-4-31B & 7.4023 & 0.3366 & 7,019,527  \\
\midrule
Warnan-Lite-Base & 4.0821 & 0.2365 & 7,019,527 \\
Gemma-4-12B & 7.6981 & 0.3432 & 7,019,527 \\
\midrule
Llama-3.1-8B & 3.6041 & 0.3836 & 12,490,868  \\
Qwen3-8B & 2.4934 & 0.4771 & 21,797,585  \\
Qwen3.5-27B & 6.5307 & 0.7072 & 15,732,080  \\
Qwen3.5-9B & 8.8291 & 0.8209 & 15,732,080  \\
Apertus-v1.5-8B & 3.1615 & 0.2890 & 10,478,538  \\
\bottomrule
\end{tabular}
\end{center}
\end{table}

Each Warnan model shares its tokenizer with its Gemma~4 base, so token-level
perplexity is directly comparable between them. Continual pretraining reduces
perplexity from 7.40 to 3.98 for the 31B model (a 46.2\% relative reduction)
and from 7.70 to 4.08 for the 12B model (47.0\%).

Perplexity is not comparable across model families, because Gemma, Llama,
Qwen, and Apertus use different tokenizers with very different efficiency on
Nepali (Table~\ref{tab:model-selection}). Perplexity is an average loss per
token, and a model with a more fragmented tokenizer can obtain a lower
perplexity simply because each of its tokens covers less text. Qwen3-8B
illustrates this: it has the lowest perplexity in Table~\ref{tab:eval-results}
(2.49) but one of the highest BPB values (0.4771). We therefore use BPB~\citep{gao2020pile} for
cross-family comparison. BPB normalizes the total log-likelihood by the number of raw UTF-8 bytes, which are identical for all models regardless of
tokenization.

Warnan-Large-Base attains the lowest BPB of all models (0.2324), followed closely by Warnan-Lite-Base (0.2365). Relative to the other open-weight models, Warnan-Large-Base reduces BPB by 19.6\% against Apertus-v1.5-8B (0.2890), 39.4\% against Llama-3.1-8B (0.3836), and 51.3\% against Qwen3-8B (0.4771); the Qwen3.5-27B and Qwen3.5-9B models, with BPB of 0.7072 and 0.8209, are much further behind.

\subsection{Evaluation on NeCCo}
\label{sec:necco-eval}

NeCCo~\citep{shrestha2026necco} is a curated multiple choice benchmark for
culturally situated commonsense reasoning in Nepali. It covers kinship and social
hierarchy, festivals and rituals, geography, agriculture and nature, cultural etiquette,
and idioms/proverbs. Our evaluation uses 3{,}083 items in total
(1{,}293 Devanagari, 921 Romanized, 869 English).

\begin{table}[!t]
\centering
\caption{Overall and per-category accuracy (\%) on NeCCo. Macro is the
macro-average over six categories. Agri.=Agriculture, Etiq.=Cultural
Etiquette, Fest.=Festivals, Geo.=Geography, Kin.=Kinship \& Social
Hierarchy, Prov.=Proverbs/Idioms. $\Delta$ is CPT $-$ base; for Acc and Macro,
brackets give the 95\% paired bootstrap confidence interval (10{,}000 resamples,
stratified by category), and $^{*}$ marks $p<0.05$ . Best per column in \textbf{bold}.}
\label{tab:necco}
\small
\setlength{\tabcolsep}{6pt}
\begin{tabular}{lcccccccc}
\toprule
& \multicolumn{2}{c}{Overall Accuracy}
& \multicolumn{6}{c}{Per-Category Accuracy} \\
\cmidrule(lr){2-3} \cmidrule(lr){4-9}
Model & Acc (all) $\uparrow$  & Macro (cat) $\uparrow$
& Agri. & Etiq. & Fest. & Geo. & Kin. & Prov. \\
\midrule
Warnan-Large-Base
& \textbf{73.8} & \textbf{73.9}
& \textbf{60.7} & \textbf{92.3} & \textbf{79.8}
& \textbf{65.6} & \textbf{65.6} & \textbf{79.7} \\
Gemma-4-31B
& 70.3 & 70.4
& 54.6 & 90.3 & 76.5 & 62.0 & 62.0 & 76.8 \\
\rowcolor{gainblue}
\quad $\Delta$
& +3.5$^{*}$ {\scriptsize[+2.6, +4.5]} & +3.6 {\scriptsize[+2.7, +4.5]}
& +6.1 & +2.0 & +3.3 & +3.6 & +3.6 & +2.9 \\
\midrule
Warnan-Lite-Base
& 65.6 & 66.2
& 48.3 & 90.1 & 75.6 & 51.9 & 52.8 & 78.4 \\
Gemma-4-12B
& 63.1 & 63.7
& 44.6 & 87.4 & 72.2 & 50.0 & 51.9 & 75.8 \\
\rowcolor{gainblue}
\quad $\Delta$
& +2.5$^{*}$ {\scriptsize[+1.2, +3.7]} & +2.5 {\scriptsize[+1.2, +3.8]}
& +3.7 & +2.7 & +3.4 & +1.9 & +0.9 & +2.6 \\
\midrule
Llama-3.1-8B
& 50.2 & 49.6
& 40.0 & 72.9 & 53.1 & 42.2 & 47.4 & 42.1 \\
Qwen3-8B
& 47.8 & 48.0
& 30.4 & 74.7 & 52.2 & 33.5 & 46.2 & 50.8 \\
Qwen3.5-9B
& 46.6 & 46.0
& 26.1 & 59.6 & 41.9 & 52.9 & 29.1 & 66.3 \\
Apertus-v1.5-8B
& 53.3 & 52.6
& 33.0 & 78.1 & 57.8 & 47.1 & 51.1 & 48.2 \\
\bottomrule
\end{tabular}
\end{table}     

\begin{table}[!t]
\centering
\caption{Accuracy (\%) on NeCCo by script. $\Delta$ is CPT $-$ base, with the
95\% paired bootstrap confidence interval (10{,}000 resamples) in brackets.
$^{*}$ marks $p<0.05$ .}
\label{tab:necco-script}
\small
\setlength{\tabcolsep}{6pt}
\begin{tabular}{lccc}
\toprule
Model & Devanagari & Romanized & English \\
\midrule
Warnan-Large-Base & \textbf{77.9} & \textbf{69.6} & \textbf{72.3} \\
Gemma-4-31B       & 76.0 & 64.6 & 67.8 \\
\rowcolor{gainblue}
\quad $\Delta$
& +1.9$^{*}$ {\scriptsize[+0.5, +3.2]}
& +5.0$^{*}$ {\scriptsize[+3.3, +6.7]}
& +4.5$^{*}$ {\scriptsize[+2.7, +6.4]} \\
\midrule
Warnan-Lite-Base  & 70.0 & 61.8 & 63.1 \\
Gemma-4-12B       & 68.6 & 58.0 & 60.4 \\
\rowcolor{gainblue}
\quad $\Delta$
& +1.4 {\scriptsize[$-$0.4, +3.1]}
& +3.8$^{*}$ {\scriptsize[+1.1, +6.5]}
& +2.7$^{*}$ {\scriptsize[+0.2, +5.1]} \\
\bottomrule
\end{tabular}
\end{table}

Table~\ref{tab:necco} shows that CPT improves both overall and macro accuracy
at both model sizes. At 12B, Warnan-Lite-Base increases overall accuracy from
63.1\% to 65.6\% (+2.5 points, 95\% CI [+1.2, +3.7]) and macro accuracy from
63.7\% to 66.2\%. At 31B, Warnan-Large-Base increases overall accuracy from
70.3\% to 73.8\% (+3.5 points, 95\% CI [+2.6, +4.5]) and macro accuracy from
70.4\% to 73.9\%. Both overall gains are significant, and the gain is positive in all six categories at both sizes.
Table~\ref{tab:necco-script} shows that CPT improves accuracy in all three
scripts at both model sizes. The gains in English and Romanized show
that the knowledge learned during CPT also transfers to the other scripts ~\citep{qi2023crosslingual}.

\subsection{Evaluation on Global-MMLU}
\label{sec:mmlu_eval}

We evaluate the models on the Nepali (\texttt{ne}) subset of
Global-MMLU~\citep{singh2025globalmmlu} 2,058 are labelled culturally
agnostic (CA) and 792 culturally sensitive (CS). We evaluate on this annotated CA+CS
subset and report overall accuracy on it (All), macro accuracy (the mean of CA and CS),
and accuracy on each subset (Table~\ref{tab:mmlu_ne}). 

\begin{table}[t]
\centering
\caption{Accuracy (\%) on the annotated CA+CS subset (2,850 questions) of the Nepali
(\texttt{ne}) Global-MMLU test set. All: overall accuracy; Macro: mean of the CA and CS
accuracies. For the Warnan/Gemma pairs, 95\% confidence intervals are given below each
value, and the shaded rows give the paired difference Warnan $-$ Gemma with its paired
bootstrap 95\% CI. Bold marks the better
model within each pair.}
\label{tab:mmlu_ne}
\small
\setlength{\tabcolsep}{5pt}
\begin{tabular}{lcccc}
\toprule
\textbf{Model} & \textbf{All} & \textbf{Macro} & \textbf{CA} & \textbf{CS} \\
\midrule
Warnan-Large-Base
 & \shortstack{\textbf{78.95}}
 & \shortstack{\textbf{79.83}}
 & \shortstack{\textbf{77.84}}
 & \shortstack{\textbf{81.82}} \\
Gemma-4-31B
 & \shortstack{76.67}
 & \shortstack{77.63}
 & \shortstack{75.46}
 & \shortstack{79.80} \\
\rowcolor{gainblue}
\emph{$\Delta$  }
 & \shortstack{\emph{+2.28}\\{\scriptsize[+1.40, +3.19]}}
 & \shortstack{\emph{+2.20}\\{\scriptsize[+1.20, +3.23]}}
 & \shortstack{\emph{+2.38}\\{\scriptsize[+1.31, +3.45]}}
 & \shortstack{\emph{+2.02}\\{\scriptsize[+0.25, +3.79]}} \\
\midrule
Warnan-Lite-Base
 & \shortstack{\textbf{68.00}}
 & \shortstack{\textbf{68.64}}
 & \shortstack{\textbf{67.20}}
 & \shortstack{\textbf{70.08}} \\
Gemma-4-12B
 & \shortstack{65.74}
 & \shortstack{66.30}
 & \shortstack{65.05}
 & \shortstack{67.55} \\
\rowcolor{gainblue}
\emph{$\Delta$ }
 & \shortstack{\emph{+2.25}\\{\scriptsize[+0.91, +3.62]}}
 & \shortstack{\emph{+2.33}\\{\scriptsize[+0.78, +4.17]}}
 & \shortstack{\emph{+2.14}\\{\scriptsize[+0.63, +3.60]}}
 & \shortstack{\emph{+2.53}\\{\scriptsize[$-$0.13, +5.81]}} \\
\midrule
Llama-3.1-8B      & 44.77 & 44.75 & 44.80 & 44.70 \\
Qwen3-8B          & 57.89 & 57.10 & 58.89 & 55.30 \\
Mistral-7B        & 48.77 & 49.81 & 47.47 & 52.15 \\
Apertus-v1.5-8B   & 51.09 & 51.65 & 50.39 & 52.90 \\
\bottomrule
\end{tabular}
\end{table}

CPT improves Global-MMLU accuracy at both scales. Relative to Gemma-4-31B,
Warnan-Large-Base raises overall accuracy from 76.67\% to 78.95\% (+2.28 points, paired
95\% CI [+1.40, +3.19]) and macro accuracy from 77.63\% to 79.83\% (+2.20), with
significant gains on both CA (+2.38) and CS questions (+2.02). Relative to Gemma-4-12B,
Warnan-Lite-Base raises overall accuracy from 65.74\% to 68.00\% (+2.25 points, paired
95\% CI [+0.91, +3.62]) and macro accuracy from 66.30\% to 68.64\% (+2.33), with a
significant gain on CA (+2.14).

\subsection{Catastrophic Forgetting on English MMLU}
\label{sec:mmlu_evaluation}

\begin{figure}[!htbp]
    \centering
    \includegraphics[width=0.8\linewidth]{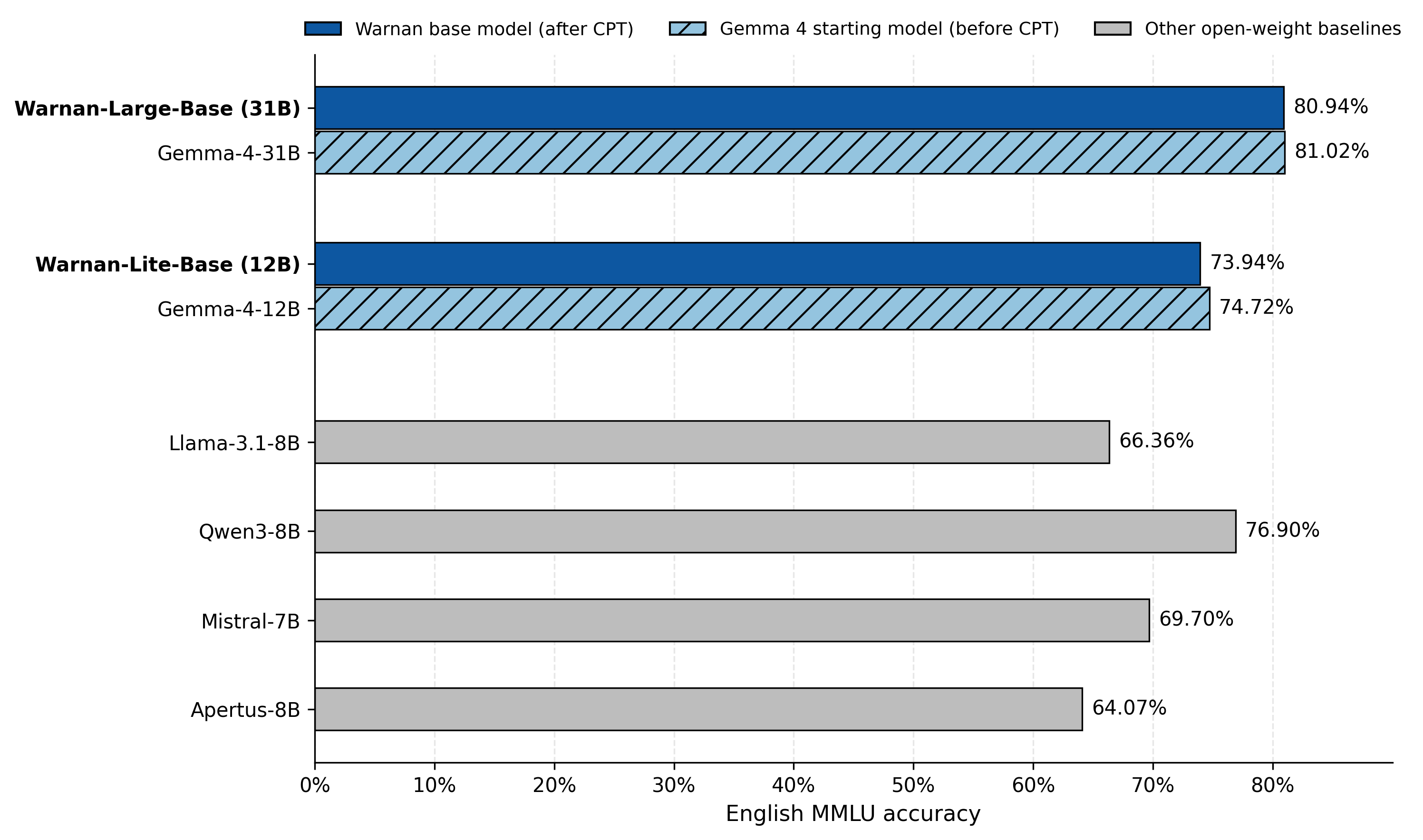}
    \caption{Performance comparison of Warnan and baseline LLMs on the English MMLU benchmark. Paired bars show the performance of the CPT models and their corresponding Gemma~4 base models.}
    \label{fig:mmlu_on_english}
\end{figure}

To assess catastrophic forgetting after CPT, we evaluate the models on English
MMLU~\citep{hendrycks2021mmlu} (14,042 test questions across 57 subjects) and report
accuracy (Figure~\ref{fig:mmlu_on_english}).

The CPT models retain nearly all of the
general capabilities of their base models: Warnan-Large-Base reaches 80.94\% against 81.02\%
for Gemma-4-31B ($-0.08$ points), and Warnan-Lite-Base reaches 73.94\% against 74.72\% for
Gemma-4-12B ($-0.78$ points). Nepali CPT therefore causes minimal degradation in
English general knowledge and no severe catastrophic forgetting, consistent with the
observation that LoRA-based adaptation forgets less of the source-domain capabilities
than full fine-tuning~\citep{biderman2024lora}. 

\section{Evaluation of Instruction-Tuned Models}
\label{sec:it-evaluation}

We evaluate Warnan-Lite and Warnan-Large on the 3K-sample held-out test splits of three
Nepali tasks: summarization, question answering (QA), and English$\rightarrow$Nepali
translation. Outputs are scored with reference-based metrics, chrF++~\citep{popovic2017chrf},
BERTScore~\citep{zhang2020bertscore}, token-level F1 (QA) and BLEU~\citep{papineni2002bleu}
(translation), and by GPT-4o~\citep{openai2024gpt4o} as an LLM judge
(Appendix~\ref{sec:it-metrics}). For each size, we report the LoRA rank selected by
validation perplexity ($r{=}32$ for Warnan-Lite, $r{=}64$ for Warnan-Large), which also
achieves the highest task-averaged judge Overall score (all ranks in
Appendix~\ref{app:it-ranks}), and compare against the official Gemma-4-12B-IT and
Gemma-4-31B-IT (Table~\ref{tab:it-main}). BLEU is low for all systems because its
word-level matching penalizes Nepali's agglutinative morphology (postpositions attached
to stems) and each source has a single, loosely worded reference; we therefore use
character-level chrF++ to assess adequacy. Qualitative examples and multi-turn
conversations are given in Appendices~\ref{app:qualitative} and~\ref{app:multiturn}.

\vspace{-4pt}

\begin{table}[!htbp]
\centering
\caption{Instruction-tuned models on the held-out Nepali tasks. Judge scores (GPT-4o,
1--5) and their mean (\emph{Overall}); higher is better for all metrics. Faith.=faithfulness,
Cover.=coverage, Concise.=conciseness, Corr.=correctness, Compl.=completeness,
Relev.=relevance, Acc.=accuracy, Termin.=terminology.}
\label{tab:it-main}
\small
\setlength{\tabcolsep}{1pt}
\renewcommand{\arraystretch}{1.2}

\begin{tabular*}{\textwidth}{@{\extracolsep{\fill}}l*{7}{c}@{}}
\toprule
\multicolumn{8}{c}{\textbf{Summarization}} \\
\midrule
\textbf{Model} & \textbf{chrF++} & \textbf{BERTScore} & \textbf{Faith.} & \textbf{Cover.} & \textbf{Concise.} & \textbf{Fluency} & \textbf{Overall} \\
\midrule
Gemma-4-12B-IT & 45.13 & 82.46 & 4.54 & 4.10 & 3.24 & 3.62 & 3.87 \\
Gemma-4-31B-IT & 47.68 & 84.78 & 4.78 & 4.12 & 4.08 & 4.92 & 4.47 \\
Warnan-Lite   & 46.38 & 85.03 & 4.63 & 4.08 & 3.33 & 3.94 & 4.00 \\
Warnan-Large  & 48.32 & 88.86 & 4.92 & 4.14 & 4.66 & 4.95 & 4.67 \\
\bottomrule
\end{tabular*}

\vspace{4pt}

\begin{tabular*}{\textwidth}{@{\extracolsep{\fill}}l*{8}{c}@{}}
\toprule
\multicolumn{9}{c}{\textbf{Question Answering}} \\
\midrule
\textbf{Model} & \textbf{F1} & \textbf{chrF++} & \textbf{BERTScore} & \textbf{Corr.} & \textbf{Compl.} & \textbf{Relev.} & \textbf{Fluency} & \textbf{Overall} \\
\midrule
Gemma-4-12B-IT & 15.32 & 30.76 & 83.65 & 3.24 & 3.14 & 3.21 & 3.23 & 3.20 \\
Gemma-4-31B-IT & 16.60 & 31.28 & 82.17 & 3.61 & 3.24 & 3.62 & 4.02 & 3.62 \\
Warnan-Lite   & 16.96 & 31.14 & 84.24 & 3.51 & 3.23 & 3.25 & 3.48 & 3.37 \\
Warnan-Large  & 17.04 & 31.59 & 83.82 & 3.76 & 3.32 & 3.83 & 4.07 & 3.74 \\
\bottomrule
\end{tabular*}

\vspace{4pt}

\begin{tabular*}{\textwidth}{@{\extracolsep{\fill}}l*{7}{c}@{}}
\toprule
\multicolumn{8}{c}{\textbf{Translation (English$\rightarrow$Nepali)}} \\
\midrule
\textbf{Model} & \textbf{chrF++} & \textbf{BLEU} & \textbf{Acc.} & \textbf{Compl.} & \textbf{Fluency} & \textbf{Termin.} & \textbf{Overall} \\
\midrule
Gemma-4-12B-IT & 18.65 & 1.41 & 3.95 & 2.42 & 3.88 & 4.13 & 3.60 \\
Gemma-4-31B-IT & 20.23 & 1.54 & 4.12 & 4.10 & 4.34 & 4.55 & 4.27 \\
Warnan-Lite   & 19.15 & 1.43 & 4.01 & 2.50 & 3.91 & 4.21 & 3.66 \\
Warnan-Large  & 22.01 & 1.65 & 4.33 & 4.13 & 4.55 & 4.65 & 4.42 \\
\bottomrule
\end{tabular*}
\end{table}

\vspace{-6pt}

Both Warnan models achieve higher chrF++ and judge Overall scores than the same-size
Gemma-4-IT models on all three tasks. The gains are largest for Warnan-Large on
summarization (+0.20 Overall) and translation (+1.78 chrF++, +0.15 Overall), and smaller
for Warnan-Lite, whose summarization coverage is on par with Gemma-4-12B-IT.

\subsection{Human Evaluation}
\label{sec:human-eval}

We complement the automatic evaluation with two human studies involving 20 native
Nepali speakers. First, to validate the LLM-as-a-judge results, annotators rated the
outputs of Warnan-Lite and Warnan-Large on 100 randomly sampled test items per task,
using the same task-specific criteria and 1--5 scale as the GPT-4o judge. Human
Overall scores are high for both models and reproduce the task ranking
of the automatic evaluation, which supports the validity of GPT-4o as an evaluator
for Nepali generation and confirms that the responses of both models are acceptable
to native speakers. Second, to compare Warnan-Large directly with its base model, we
generated answers to 30 questions with Warnan-Large and Gemma-4-31B-IT using
identical sampling parameters and random seeds, and asked the same annotators to
select the better answer in each anonymized pair, yielding 600 judgments in total. Warnan-Large was preferred in 418 of the 600 judgments.

These results show that the improvements measured by the LLM judge
correspond to a clear preference among native speakers. Per-criterion ratings are
reported in Appendix~\ref{app:human-eval}.

\subsection{Multi-Turn Conversation}
\label{sec:multiturn}

To evaluate context retention, we construct 200 four-turn Nepali conversations (10 in
each of 20 categories) whose later turns refer to or reuse information from earlier
turns. Warnan-Large and Gemma-4-31B-IT respond with the full conversation history as
input, and GPT-4o rates each conversation on accuracy, completeness, fluency, and
terminology (1--5, averaged over three runs). Warnan-Large scores 4.32 Overall versus
4.15 for Gemma-4-31B-IT, a paired difference of $+0.17$ (95\% bootstrap CI
[+0.08, +0.26]; Wilcoxon $p<10^{-4}$), showing that it maintains coherent,
context-aware dialogue suitable for Nepali conversational assistants. Per-category
results and example conversations are in Appendix~\ref{app:multiturn}.

\section{Ablation: Effect of CPT}
\label{sec:ablation-cpt}

To isolate the contribution of CPT, we instruction-tune the original pretrained
Gemma~4 checkpoints directly, keeping everything else identical to Warnan-Lite and
Warnan-Large: instruction-tuning data, LoRA rank ($r{=}32$ for 12B, $r{=}64$ for 31B),
hyperparameters (Table~\ref{tab:hyperparams_IF}), and evaluation protocol. The two
settings thus differ only in whether the starting model has undergone Nepali CPT
(Table~\ref{tab:ablation-cpt}).

\begin{table}[!htbp]
\centering
\caption{Effect of CPT on instruction-tuned performance (chrF++ and GPT-4o judge
Overall, 1--5). \emph{IT only}: our instruction tuning applied to the pretrained
Gemma~4 model; \emph{CPT\,+\,IT}: Warnan; Gemma-4-IT: official instruction-tuned
models (Table~\ref{tab:it-main}). Bold: best per size; shaded: gain of CPT\,+\,IT over
IT only.}
\label{tab:ablation-cpt}
\small
\setlength{\tabcolsep}{5pt}
\begin{tabular}{llcccccc}
\toprule
 & & \multicolumn{2}{c}{\textbf{Summarization}} & \multicolumn{2}{c}{\textbf{QA}} & \multicolumn{2}{c}{\textbf{Translation}} \\
\cmidrule(lr){3-4} \cmidrule(lr){5-6} \cmidrule(lr){7-8}
\textbf{Size} & \textbf{Model} & chrF++ & Overall & chrF++ & Overall & chrF++ & Overall \\
\midrule
12B & Gemma-4-12B-IT              & 45.13 & 3.87 & 30.76 & 3.20 & 18.65 & 3.60 \\
    & IT only (no CPT)            & 44.32 & 3.96 & 30.28 & 3.25 & 19.06 & 3.36 \\
    & Warnan-Lite (CPT\,+\,IT)    & \textbf{46.38} & \textbf{4.00} & \textbf{31.14} & \textbf{3.37} & \textbf{19.15} & \textbf{3.66} \\
\rowcolor{gainblue}
    & \emph{Gain from CPT}        & \emph{+2.06} & \emph{+0.04} & \emph{+0.86} & \emph{+0.12} & \emph{+0.09} & \emph{+0.30} \\
\midrule
31B & Gemma-4-31B-IT              & 47.68 & 4.47 & 31.28 & 3.62 & 20.23 & 4.27 \\
    & IT only (no CPT)            & 44.73 & 4.50 & 30.91 & 3.63 & 19.13 & 4.32 \\
    & Warnan-Large (CPT\,+\,IT)   & \textbf{48.32} & \textbf{4.67} & \textbf{31.59} & \textbf{3.74} & \textbf{22.01} & \textbf{4.42} \\
\rowcolor{gainblue}
    & \emph{Gain from CPT}        & \emph{+3.59} & \emph{+0.17} & \emph{+0.68} & \emph{+0.11} & \emph{+2.88} & \emph{+0.10} \\
\bottomrule
\end{tabular}
\end{table}

CPT\,+\,IT outperforms IT only on every task and metric at both scales, with the
largest gains in 31B summarization (+3.59 chrF++) and translation (+2.88 chrF++).
Without CPT, our instruction tuning only matches the official Gemma-4-IT models,
indicating that Warnan's advantage stems largely from Nepali CPT rather than from the
instruction data alone.

\section{Quantization for Deployment}
\label{sec:quantization}

For deployment, we quantize Warnan-Lite and Warnan-Large with two post-training
schemes, dynamic FP8~\citep{micikevicius2022fp8,kuzmin2022fp8} and GPTQ
INT4~\citep{frantar2023gptq} (recipes in Appendix~\ref{app:quant}), and evaluate them
on the held-out summarization, QA, and translation test sets
(Section~\ref{sec:it-evaluation}). Quantization reduces checkpoint size by $1.8\times$ with FP8 (to 13\,GB and 32\,GB) and
by up to $3.3\times$ with GPTQ INT4 (to 7.3\,GB and 18\,GB), while response quality remains
nearly unchanged: chrF++ stays within 1.32 points of BF16 on every task (Table~\ref{tab:quant}).

\begin{table}[!htbp]
\centering
\caption{Downstream quality and checkpoint size (GB) of the quantized Warnan models,
with BF16 (Table~\ref{tab:it-main}) as reference. All quality metrics are on a 0--100
scale; higher is better.}
\label{tab:quant}
\small
\setlength{\tabcolsep}{4.5pt}
\begin{tabular}{llrrrrrrrr}
\toprule
 & & \multicolumn{2}{c}{Summarization} & \multicolumn{3}{c}{QA} & \multicolumn{2}{c}{Translation} & \\
\cmidrule(lr){3-4}\cmidrule(lr){5-7}\cmidrule(lr){8-9}
Model & Precision & chrF++ & BERTScore & F1 & chrF++ & BERTScore & chrF++ & BLEU & Memory \\
\midrule
Warnan-Lite  & BF16        & 46.38 & 85.03 & 16.96 & 31.14 & 84.24 & 19.15 & 1.43 & 23  \\
(12B)        & FP8-Dynamic & 45.27 & 85.02 & 15.34 & 30.45 & 84.25 & 18.32 & 1.38 & 13  \\
             & GPTQ INT4   & 46.08 & 85.08 & 16.45 & 30.78 & 84.29 & 18.67 & 1.40 & 7.3 \\
\midrule
Warnan-Large & BF16        & 48.32 & 88.86 & 17.04 & 31.59 & 83.82 & 22.01 & 1.65 & 59  \\
(31B)        & FP8-Dynamic & 47.56 & 88.72 & 16.21 & 30.27 & 83.78 & 21.67 & 1.54 & 32  \\
             & GPTQ INT4   & 48.21 & 88.64 & 16.67 & 31.06 & 83.96 & 21.88 & 1.62 & 18  \\
\bottomrule
\end{tabular}
\end{table}

\section{Conclusion}
\label{sec:conclusion}

We presented Warnan, a family of Nepali-adapted language models built by
LoRA-based continual pretraining of Gemma~4 (12B and 31B) on a deduplicated
corpus of 12.14B Nepali tokens, followed by multi-task instruction tuning.
Gemma's tokenizer was the most efficient on Nepali among six candidates
(2.52 tokens per word), which motivated the choice of base model. Continual
pretraining reduces held-out bits-per-byte by 31.1\% (12B) and 31.0\% (31B),
and the resulting models attain the lowest BPB among all open-weight models we
evaluated. It also improves Global-MMLU (Nepali) accuracy by 2.3 points and NeCCo
accuracy by 2.5 and 3.5 points for the 12B and 31B models, respectively, while English
MMLU accuracy changes by less than one point
($-0.78$ and $-0.08$), indicating little catastrophic forgetting. After instruction
tuning, Warnan outperforms the official instruction-tuned Gemma~4 models of the same size
on question answering, summarization, and English-to-Nepali translation, and an ablation
shows that CPT improves every instruction-tuned task at both scales
compared with instruction tuning the base Gemma~4 models directly. The 31B models receive the strongest
LLM-judge ratings on all three tasks, and LoRA rank matters more for the
12B model than for the 31B model. Finally, dynamic FP8 and GPTQ INT4 quantization
retain downstream task quality (within 1.32 chrF++ of BF16) while reducing weight memory
by up to $3.3\times$.

\paragraph{Limitations and future work.}
First, our corpus is dominated by news and translated encyclopedic text, and we adapt
with LoRA for a single epoch. A larger corpus covering under-represented domains such
as health, agriculture, finance, and local governance, combined with full-parameter or
higher-capacity adaptation, is likely to improve knowledge coverage and generation
quality. Second, our instruction-tuning data covers only three task types; broader
instruction-following data, preference alignment, and safety evaluation remain future
work. Finally, the many other languages spoken in Nepal are largely absent from
current training data, and extending the corpus, benchmarks, and instruction data to
them is an important step toward language technology that serves all communities in
Nepal.

\paragraph{Broader Impact Statement.}
The training data sources are described in Section~\ref{sec:data} and
Appendix~\ref{app:nepali-data}. Because much of this data is web-derived, it may contain
copyrighted material, personal information, or harmful content that our processing
cannot fully remove. It may also carry cultural and social biases, for example
favoring the perspectives and norms of dominant communities over smaller ethnic,
regional, or linguistic groups, which are unequally represented in the available data.
The models may therefore generate inaccurate, biased, or culturally inappropriate
content. Since our evaluation covers selected tasks and benchmarks rather than a
comprehensive assessment of safety, fairness, or real-world reliability, outputs should be reviewed by humans before use in high-stakes applications. Although the models are
intended for research on Nepali language adaptation, they could also be misused to
produce misleading or harmful content. The released weights will respect the licenses
of the base models and data and will be accompanied by documentation of these
limitations and risks.

\newpage

\makeatletter
\if@accepted
\subsubsection*{Acknowledgments}
\label{sec:acknowledgement}

This work was supported as part of the “Swiss AI initiative” by a grant from the Swiss National Supercomputing Centre (CSCS) under project ID a0264 on Alps
\fi
\makeatother

\bibliographystyle{tmlr}
\bibliography{tmlr}

\newpage

\appendix

\newcounter{sbspair}
\newtcolorbox{leftpane}[2][]{%
  enhanced, colback=engBack, colframe=engFrame,
  boxrule=0.6pt, arc=5pt, outer arc=5pt,
  left=6pt, right=6pt, top=7pt, bottom=5pt,
  fontupper=\small, fonttitle=\bfseries\footnotesize, coltitle=white,
  title=#2,
  attach boxed title to top left={yshift=-2mm, xshift=4mm},
  boxed title style={boxrule=0pt, arc=3pt, colback=engFrame},
  #1}
\newtcolorbox{rightpane}[2][]{%
  enhanced, colback=nepBack, colframe=nepFrame,
  boxrule=0.6pt, arc=5pt, outer arc=5pt,
  left=6pt, right=6pt, top=7pt, bottom=5pt,
  fontupper=\small, fonttitle=\bfseries\footnotesize, coltitle=white,
  title=#2,
  attach boxed title to top left={yshift=-2mm, xshift=4mm},
  boxed title style={boxrule=0pt, arc=3pt, colback=nepFrame},
  #1}

\definecolor{sbsBack}{HTML}{EEF4FB}
\definecolor{sbsFrame}{HTML}{B7CDE6}
\newtcolorbox{sbsouter}{%
  enhanced, colback=sbsBack, colframe=sbsFrame,
  boxrule=0.5pt, arc=6pt, outer arc=6pt,
  left=6pt, right=6pt, top=8pt, bottom=6pt}
\newcommand{\sidebyside}[4]{%
  \stepcounter{sbspair}%
  \par\noindent
  \begin{sbsouter}%
  \begin{minipage}[t]{0.49\linewidth}\vspace{0pt}%
    \begin{leftpane}[equal height group=sbs\arabic{sbspair}]{#1}#2\end{leftpane}%
  \end{minipage}\hfill
  \begin{minipage}[t]{0.49\linewidth}\vspace{0pt}%
    \begin{rightpane}[equal height group=sbs\arabic{sbspair}]{#3}#4\end{rightpane}%
  \end{minipage}%
  \end{sbsouter}\par\vspace{6pt}}

\newtcolorbox{promptbox}[1]{%
  enhanced, colback=instBack, colframe=instFrame,
  boxrule=0.7pt, arc=6pt, outer arc=6pt,
  left=8pt, right=8pt, top=8pt, bottom=8pt,
  fonttitle=\bfseries\small, coltitle=white, colbacktitle=instFrame,
  title=#1,
  attach boxed title to top left={yshift=-2mm, xshift=4mm},
  boxed title style={boxrule=0pt, arc=3pt, colback=instFrame}}

\makeatletter
\newcommand{\appneedspace}[1]{\par\penalty-100\begingroup
  \setlength{\dimen@}{#1}%
  \vskip\z@\@plus\dimen@\penalty-100\vskip\z@\@plus-\dimen@
  \vskip\dimen@\penalty9999\vskip-\dimen@\vskip\z@skip\endgroup}
\makeatother

\section{Nepali Corpus Details}
\label{app:nepali-data}

\subsection{Per-Source Statistics}
\label{app:source-stats}

Table~\ref{tab:nepali-sources-full} lists all 11 sources with their dominant
domain, token count and share of the corpus \emph{before} deduplication, computed
with the Gemma tokenizer.
Descriptions of the public sources follow in Appendix~\ref{sec:source-domain-notes},
and our own collections are detailed in Appendix~\ref{app:our-collections}.

\begin{table}[!htbp]
\caption{Sources of the Nepali pretraining corpus, their dominant domain, size in
tokens (Gemma tokenizer) and share of the total, before deduplication. Shares may
not sum to exactly 100\% due to rounding.}
\label{tab:nepali-sources-full}
\centering
\small
\begin{tabularx}{\textwidth}{@{}rXlrr@{}}
\toprule
\textbf{\#} & \textbf{Source} & \textbf{Domain} & \textbf{Tokens (B)} & \textbf{Share (\%)} \\
\midrule
1  & IRIIS-RESEARCH Nepali Text Corpus~\citep{thapa2025development}        & News                    & 3.56   & 19.22 \\
2  & OSCAR Corpus 23.01~\citep{abadji2022towards}                           & General web             & 0.545  & 2.94 \\
3  & OSCAR Corpus 22.01~\citep{abadji2022towards}                           & General web             & 0.40   & 2.16 \\
4  & CC100 Nepali~\citep{conneau2020unsupervised,wenzek2020ccnet}           & General web             & 0.48   & 2.59 \\
5  & AI4Bharat Sangraha (Nepali, Synthetic)~\citep{khan2024indicllmsuite}  & Translated encyclopedic & 4.94   & 26.67 \\
6  & Large Scale Nepali Text Corpus (IEEE DataPort)~\citep{lamsal2020large} & News (multi-domain)     & 0.22   & 1.19 \\
7  & Nepali News Dataset (Kaggle)~\citep{pant2019nepalinews}                & News                    & 0.0058 & 0.03 \\
8  & NepBERTa Corpus~\citep{timilsina2022nepberta}                          & News                    & 1.84   & 9.93 \\
9  & FineWeb-2 (CC-MAIN-2023-50)~\citep{penedo2025fineweb2}                 & General web             & 0.80   & 4.32 \\
10 & FineWeb-2 (CC-MAIN-2026-08)~\citep{penedo2025fineweb2}                 & General web             & 0.80   & 4.32 \\
11 & Our collections (Appendix~\ref{app:our-collections})                   & Multi-domain            & 4.93   & 26.62 \\
\midrule
   & \textbf{Total (Before Deduplication)} &                         & \textbf{18.52} & \textbf{100} \\
   & \textbf{Total (After Deduplication)}  &                         & \textbf{12.14} & -- \\
\bottomrule
\end{tabularx}
\end{table}

\begin{figure}[!htbp]
\centering
\includegraphics[width=0.72\linewidth]{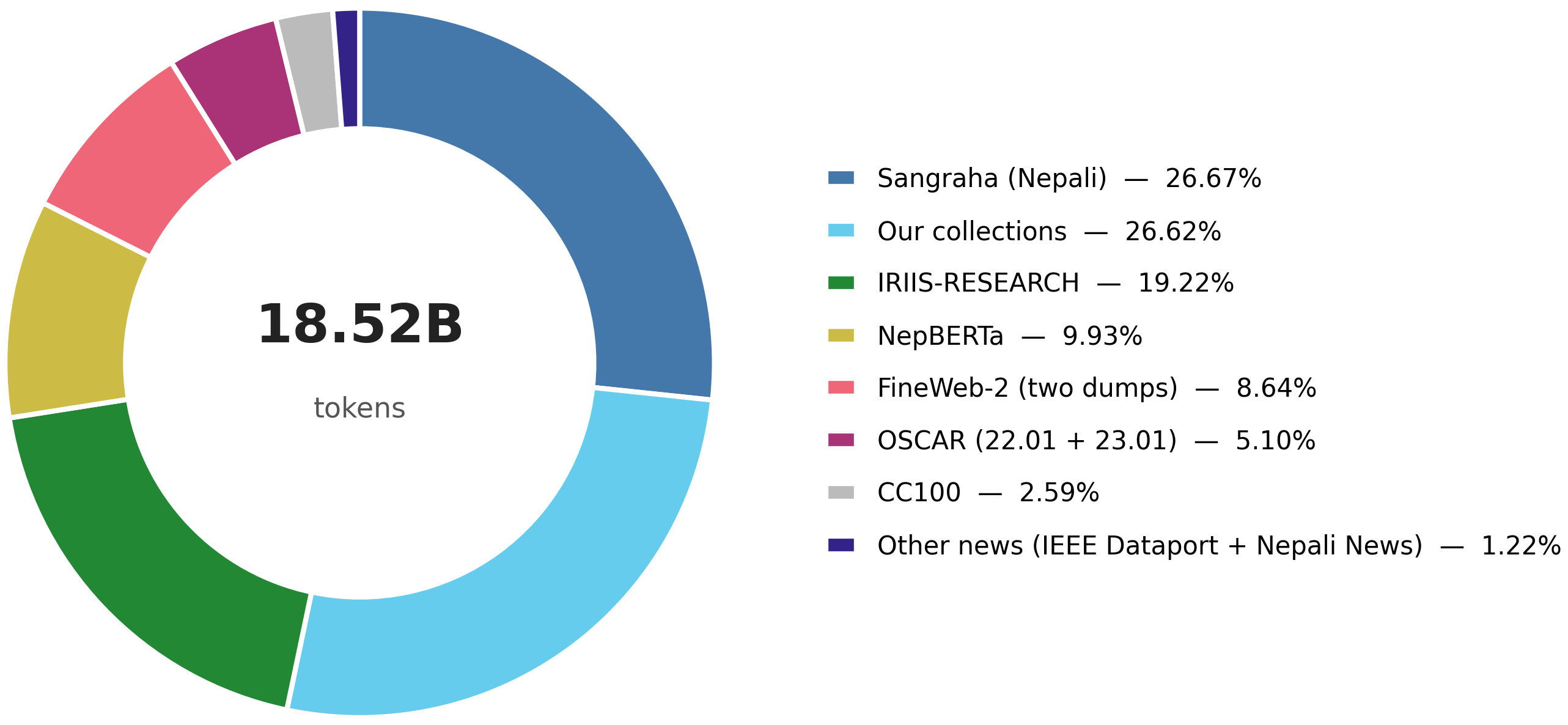}
\caption{Share of tokens by source before deduplication (18.52B tokens in total,
Gemma tokenizer). Small sources are merged for legibility: the two OSCAR dumps, the
two FineWeb-2 dumps, and the IEEE DataPort and Kaggle news corpora.}
\label{fig:nepali-pie}
\end{figure}

\subsection{Source Descriptions}
\label{sec:source-domain-notes}

\begin{itemize}
\setlength{\itemsep}{3pt}
\item \textbf{IRIIS-RESEARCH Nepali Text Corpus.} Predominantly news and
      current affairs, scraped from 99 Nepali news portals and blogs
      (e.g.\ \texttt{ekantipur}, \texttt{setopati}, \texttt{ratopati},
      \texttt{annapurnapost}, \texttt{gorkhapatraonline}). Content covers
      politics, crime, sports, entertainment and opinion, with little
      literature, science or long-form non-journalistic writing~\citep{thapa2025development}.

\item \textbf{OSCAR (22.01 / 23.01).} Filtered Common Crawl dumps with no
      topic annotation; the domain mix reflects what is publicly crawlable
      in Nepali (blogs, forums, small news sites, e-commerce and government
      pages)~\citep{abadji2022towards}.

\item \textbf{CC100 Nepali.} Built by applying the CCNet pipeline to a 2018
      Common Crawl snapshot with language-ID filtering. It has a diffuse,
      non-curated domain mix similar to OSCAR~\citep{conneau2020unsupervised,wenzek2020ccnet}.

\item \textbf{AI4Bharat Sangraha (\texttt{npi\_Deva}).} The Nepali subset
      of Sangraha consists of a \emph{Verified} portion (human-verified
      websites, OCR'd PDFs, transcribed video, podcast and course content), an
      \emph{Unverified} portion (perplexity-filtered multilingual web
      corpora) and a \emph{Synthetic} portion (English Wikipedia
      machine-translated into Nepali)~\citep{khan2024indicllmsuite}. We use only the
      \emph{Synthetic} portion, so this source consists entirely of translated
      encyclopedic text.

\item \textbf{Large Scale Nepali Text Corpus (IEEE DataPort).} News-dominant
      but explicitly compiled to span News, Finance, Sports, Entertainment,
      Health, Literature and Technology ($>$90M words, 6.5M+ sentences),
      making it the most domain-diverse of the news-derived sources~\citep{lamsal2020large}.

\item \textbf{Nepali News Dataset (Kaggle).} $\sim$25{,}000 articles in 10+
      newsgroup style categories (e.g.\ Business, Economy, Entertainment,
      Literature, Opinion, Sports, Technology, Tourism). It is small but
      similar in domain shape to the IRIIS and IEEE corpora~\citep{pant2019nepalinews}.

\item \textbf{NepBERTa Corpus.} Collected from 36 popular Nepali news
      websites (0.8B words). Like IRIIS, its coverage follows the news
      cycle, with limited formal, technical or literary text~\citep{timilsina2022nepberta}.

\item \textbf{FineWeb-2 (\texttt{npi\_Deva}).} General web text from raw
      CommonCrawl dumps, filtered and deduplicated with \texttt{datatrove}
      without topic labels. It has the broadest and most recent crawl
      coverage of the three web-crawl sources, so it is likely the most
      diverse but also the noisiest~\citep{penedo2025fineweb2}.
\end{itemize}

\subsection{Our Collections}
\label{app:our-collections}

Our collections target domain gaps left by the news-heavy corpora above. They
total 4.93B tokens before deduplication; Table~\ref{tab:our-collections}
summarizes their composition.

\begin{table}[!htbp]
\caption{Composition of our own collections (4.93B tokens in total before
deduplication; per-domain token counts are not broken down here).}
\label{tab:our-collections}
\centering
\small
\begin{tabularx}{\textwidth}{@{}>{\raggedright\arraybackslash}p{2.9cm}>{\raggedright\arraybackslash}X>{\raggedright\arraybackslash}p{3.6cm}@{}}
\toprule
\textbf{Domain} & \textbf{Source} & \textbf{Register / contribution} \\
\midrule
Legal and legislative & OCR'd documents from the Supreme Court of Nepal and the Federal Parliament (mostly parliamentary proceedings and debates) & Formal legal and political register \\
\addlinespace
Spoken / conversational & Transcripts of YouTube news, entertainment and podcast channels & Informal, colloquial register \\
\addlinespace
Literature & Novels by Nepali authors; OCR'd books from \texttt{archive.org} and \texttt{pustakalaya.org} & Narrative and literary prose \\
\addlinespace
Education & School-level Nepali subject textbooks & Formal, pedagogical register \\
\addlinespace
Translated science and reference & OpenStax and Project Gutenberg books translated from English with IndicTrans2~\citep{gala2023indictrans2} (samples in Appendix~\ref{app:translation}) & Science and technology coverage \\
\bottomrule
\end{tabularx}
\end{table}

\subsection{Machine Translation of English Books}
\label{app:translation}

We used IndicTrans2~\citep{gala2023indictrans2}
(\texttt{ai4bharat/indictrans2-en-indic-1B}) for English-to-Nepali machine
translation of books from OpenStax and Project Gutenberg.
Figure~\ref{fig:mt-samples} shows sample outputs of the model.

\begin{figure}[!htbp]
\centering
\sidebyside{English (source)}{%
The following Work is delivered to the world as the first of a series of
performances, which the favorable reception of this will induce the
Writer to publish. His purpose is neither selfish nor temporary, but
aims at the illustration of some important branches of the moral
constitution of man. Whether this tale will be classed with the
ordinary or frivolous sources of amusement, or be ranked with the few
productions whose usefulness secures to them a lasting reputation, the
reader must be permitted to decide.%
}{Nepali (IndicTrans2 output)}{\begin{nepali}%
यस कृतिलाई लेखकले प्रस्तुत गर्न लागेका रचनाहरूको शृङ्खलामध्ये पहिलोका रूपमा संसारसामु प्रस्तुत गरेका छन्। यस कृतिले पाठकहरूबाट अनुकूल प्रतिक्रिया प्राप्त गरेमा लेखकलाई यस शृङ्खलाका अन्य रचनाहरू पनि प्रकाशित गर्न प्रोत्साहन मिल्नेछ। लेखकको उद्देश्य न त स्वार्थप्रेरित छ, न त क्षणिक नै; बरु मानवको नैतिक चरित्रका केही महत्त्वपूर्ण पक्षहरूलाई उजागर गर्नु यस कृतिको मूल ध्येय हो। यो कथालाई मनोरञ्जनका सामान्य वा हल्का स्रोतहरूमध्ये राखिने हो, अथवा आफ्नो उपयोगिताका कारण दीर्घकालसम्म ख्याति प्राप्त गर्ने थोरै उत्कृष्ट साहित्यिक कृतिहरूमध्ये गणना गरिने हो, त्यसको निर्णय गर्ने अधिकार पाठकलाई नै दिनुपर्छ। %
\end{nepali}}
\sidebyside{English (source)}{%
They made the circuit several times, then leaving the wheel, wandered
slowly through the fairylike scene that lay between them and the
Peristyle, where the young men who lodged on shore bade good-night and
the others entered their waiting boat and returned for the night to
their floating home. Weary with the day's sight-seeing and soon
retired to their state-rooms; but Lucilla, noticing that her father had
remained on deck, hastened back again for the bit of private chat with
him of which she was so fond, yet in these days could so seldom get.%
}{Nepali (IndicTrans2 output)}{\begin{nepali}%
उनीहरूले सवारीको चक्कर धेरै पटक लगाए। त्यसपछि चक्काबाट ओर्लिएर उनीहरू बिस्तारै त्यो परीको लोकजस्तै मनमोहक दृश्यावलीमा विचरण गर्न थाले, जुन उनीहरू र पेरिस्टाइलको बीचमा फैलिएको थियो। त्यहाँ किनारमा बसोबास गर्ने युवाहरूले शुभरात्रि भन्दै बिदा भए भने अरूहरू आफ्नो प्रतीक्षामा रहेको डुङ्गामा चढेर रात बिताउने आफ्नो तैरिरहेको घरतर्फ फर्किए। दिनभरि दृश्यावलोकन गर्दा थाकेका उनीहरू आ-आफ्ना विश्रामकक्षमा गएर चाँडै सुत्न तयार भए। तर लुसिलाले आफ्ना बुबा अझै पनि डेकमै रहेको देखिन्। त्यसैले उनी हतारिँदै फेरि उनीकहाँ फर्किइन्, किनकि उनलाई बुबासँग एकान्तमा बसेर केहीबेर कुराकानी गर्न निकै मन पर्थ्यो। तर पछिल्ला दिनहरूमा यस्तो अवसर उनले विरलै मात्र पाउने गरेकी थिइन्।%
\end{nepali}}
\vspace{-4pt}
\caption{Sample English-to-Nepali translations produced by IndicTrans2 for the
translated science and reference portion of our collections.}
\label{fig:mt-samples}
\end{figure}

\section{Data Processing and Contamination}
\label{app:data-processing}

\paragraph{Cleaning.} Before deduplication, all sources, including our own
collections, are processed with the same cleaning pipeline, applied on top of the
language identification and quality filtering already performed by the releases of
OSCAR, CC100, FineWeb-2 and Sangraha. First, text is Unicode NFC normalized so that
visually identical Devanagari characters share a single encoding; HTML and markup
residue, URLs, e-mail addresses and control characters are removed and whitespace is
normalized, while zero-width joiner and non-joiner characters are kept because they
affect Devanagari conjunct rendering. Second, only documents that are predominantly
written in Devanagari and identified as Nepali are retained, which removes
English-dominant text and other Devanagari-script languages such as Hindi and
Marathi. Third, heuristic quality filters discard documents that are very short,
have a high ratio of symbols or digits to words, or are dominated by repeated lines,
and recurring boilerplate lines such as navigation menus, sharing prompts and cookie
notices are removed. Fourth, source-specific cleanup is applied: for scanned legal
documents and books, pages with a high proportion of malformed or non-Devanagari
character sequences are discarded, and for video and podcast transcripts, empty and
single-word segments are removed. Finally, text is segmented into sentences on the
danda (\texttt{।}), \texttt{?} and \texttt{!}; these sentences are the unit of the
SHA-1 deduplication described in Section~\ref{sec:data}. To avoid removing short,
generic sentences that legitimately recur across unrelated documents, the
deduplication additionally imposes an adjacency constraint: content is discarded
only when a run of consecutive sentences matches, in the same order, a previously
seen sequence. This removes re-publications of the same document across sources
while preserving isolated repeated sentences.

\paragraph{Splits.} After deduplication, approximately 2M words are reserved for
validation and another 2M words for testing. Both sets are sampled from multiple
source files to cover diverse domains and are excluded from training, and the
remaining 12.136B tokens are used for continual pretraining. For instruction
tuning, we use 40K training, 3K validation and 3K test samples per task
(120K/9K/9K in total). The validation and test samples are drawn at random with
the same source proportions as the training split, and the three splits are
disjoint; a near duplicate check between the training, validation and test splits found no overlapping samples. The validation split is used only for checkpoint selection, and all
reported instruction-tuning results are on the test split.

\paragraph{Contamination.} We measured word 8- and 13-gram overlap (after NFC
normalization, lower-casing and punctuation removal) between each benchmark item
and both the CPT corpus and the SFT data. No benchmark item overlaps the SFT data.
In the CPT corpus, 19 of 2,850 Global-MMLU items (0.67\%) share at least one
8-gram, but none has an overlap ratio $\geq 0.5$ and none shares a 13-gram. Only
2 of 3,083 NeCCo items (0.06\%) overlap substantially ($\geq 0.8$ at both $n$).
We kept all items, since removing them would change NeCCo accuracy by at most
0.07 points.

\section{Instruction-Tuning Data Examples}
\label{app:IT-examples}

This appendix shows representative training examples for each task from the
120K-sample multi-task instruction-tuning dataset (Section~\ref{sec:data}).
Each example consists of a user turn and the target assistant turn.

\subsection{Summarization}

\nepaliinstruction{Summarization}{
निम्न समाचारको सारांश दिनुहोस्:

विगत दुई दिनमा राज्यभरिका स्वास्थ्यकर्मी, सामाजिक कार्यकर्ता र जन आरोग्य अभियानसँग सम्बन्धित कार्यकर्ताहरूको १,३०० हस्तलिखित पोस्टकार्डहरू मुख्यमन्त्री एकनाथ शिन्दे र सार्वजनिक स्वास्थ्य मन्त्री तानाजी सावन्तको कार्यालयमा भरिएका छन् । हुलाकमार्फत पठाइएको पत्रमा राज्यको स्वास्थ्य क्षेत्रका समस्यालाई सम्बोधन गर्ने उद्देश्यले तीन वटा महत्वपूर्ण माग समावेश गरिएको छ । पहिलो माग सन् २०२४-२५ को बजेटमा राम्रो स्वास्थ्य पूर्वाधार र समानताका लागि सार्वजनिक स्वास्थ्यलाई दोब्बर बनाउने थियो । दोस्रो माग सरकारी अस्पतालमा रिक्त रहेका पदहरू तत्काल पूर्ति गर्नुपर्ने थियो । तेस्रो, सबै निजी अस्पतालहरूमा कानुनी रूपमा अनिवार्य बिरामी अधिकार लागू गर्ने थियो । गैरसरकारी संस्था र स्वास्थ्यकर्मीहरूको गठबन्धन जन आरोग्य अभियानले यस सांकेतिक आन्दोलनको नेतृत्व गर्दै राज्यका विभिन्न जिल्लाहरूबाट स्वास्थ्य अधिवक्ताहरूलाई भेला गरेको थियो । उल्लेखनीय योगदान कोल्हापुर, नासिक, नंदुरबार, गडचिरोली, उस्मानाबाद, अमरावती, सांगली, सोलापुर र परभणीबाट भएको थियो ।

जन आरोग्य अभियानका राष्ट्रिय सहसंयोजक डा. अभय शुक्लाले नान्देड अस्पतालमा हालै भएको घटनाले राज्यको स्वास्थ्य प्रणालीमा देखिएको संकटलाई उजागर गरेको बताए । स्वास्थ्य अधिवक्ताहरूले निजी अस्पतालहरूमा बिरामी अधिकार चार्टर र रेट कार्ड डिस्प्लेलाई कडाइका साथ लागू गर्न पनि माग गरेका छन् ।
}{
१,३०० भन्दा बढी स्वास्थ्यकर्मी, सामाजिक कार्यकर्ता र जन आरोग्य अभियानका सदस्यहरूले महाराष्ट्रका नेताहरूलाई पोस्टकार्ड पठाएर सार्वजनिक स्वास्थ्य कोष दोब्बर बनाउने, सरकारी अस्पतालहरूमा रिक्त पदहरू भर्ने र निजी अस्पतालहरूमा बिरामीको अधिकार कार्यान्वयन गर्ने जस्ता त्रिपक्षीय कार्यहरूको माग गरेका थिए । जन आरोग्य अभियानद्वारा समन्वय गरिएको यस अभियानले दूरदराजका क्षेत्रहरू सहित विभिन्न जिल्लाहरूबाट समर्थन जुटायो र महाराष्ट्रमा स्वास्थ्य क्षेत्रको संकटलाई सम्बोधन गर्ने महत्त्वपूर्ण आवश्यकतालाई उजागर गर्‍यो ।
}

\subsection{Question Answering}

\nepaliinstruction{Question Answering}{
कुनै विद्यार्थीले अध्ययनमा समय कम हुँदा कुन विषयलाई प्राथमिकता दिने भनेर कसरी निर्णय गर्न सक्छ?
}{
विद्यार्थीले अध्ययनमा समय कम हुँदा विषयलाई प्राथमिकता दिने निर्णय गर्न निम्नलिखित चरणहरू अपनाउन सक्छ:

१. सामग्रीको महत्त्व: प्रत्येक विषयको महत्त्वलाई मूल्यांकन गर्नुहोस्। कुन विषय परीक्षा वा ग्रेडका लागि बढी महत्त्वपूर्ण छ?

२. समयको आवश्यकताको मूल्यांकन: प्रत्येक विषयमा कति समय र प्रयास आवश्यक छ भन्ने कुरा बुझ्न प्रयास गर्नुहोस्। कठिन विषयहरूको लागि बढी समयको आवश्यकता हुन सक्छ।

३. सामग्रीको कठिनाइ: कुन विषय तपाईंलाई कठिन लाग्छ र कुन विषयमा तपाईंलाई सजिलो लाग्छ? कठिन विषयलाई प्राथमिकता दिनुहोस्।

४. पुनरावलोकनको आवश्यकता: के तपाईंले कुनै विशेष विषयमा बढी पुनरावलोकन गर्न आवश्यक छ? त्यसलाई प्राथमिकता दिनुहोस्।

५. अन्तिम म्यादहरू: परीक्षा वा परियोजनाको म्यादहरू के कति नजिक छन्? नजिकका म्याद भएका विषयलाई प्राथमिकता दिनुहोस्।

६. आवश्यकता अनुसार प्राथमिकता: भविष्यमा कुन विषय आवश्यक हुनेछ भन्ने कुरा सोच्नुहोस्, जस्तै करियरको लागि आवश्यक ज्ञान।

७. समय तालिका बनाउनुहोस्: प्राथमिकता निर्धारण गरेपछि, एक समय तालिका बनाउनुहोस् जसमा उच्च प्राथमिकता भएका विषयहरूको लागि बढी समय छुट्याइनेछ।

यी चरणहरूलाई ध्यानमा राखेर विद्यार्थीले प्रभावकारी रूपमा समयको व्यवस्थापन गरेर अध्ययन गर्न सक्छ।
}

\nepaliinstruction{Question Answering}{
कुनै संस्थाले कर्मचारीको सुझावलाई दीर्घकालीन सुधारमा प्रयोग गर्दा सुझावको प्रभाव कसरी दस्तावेज गर्न सक्छ?
}{
कुनै संस्थाले कर्मचारीको सुझावलाई दीर्घकालीन सुधारमा प्रयोग गर्दा सुझावको प्रभाव दस्तावेज गर्न निम्न तरिकाहरू अपनाउन सकिन्छ:

१. सुझावको रेकर्ड राख्नु:
कर्मचारीले दिएका सुझावहरूको पूरा विवरण रेकर्ड गर्नुहोस्।

२. सुझावको मूल्याङ्कन:
सुझावहरूको मूल्याङ्कन गर्न एक समिति गठन गर्नुहोस्। सुझावको कार्यान्वयन सम्भाव्यता र प्रभावको आधारमा प्राथमिकता निर्धारण गर्नुहोस्।

३. कार्याविधि र कार्यान्वयन:
चयन गरिएका सुझावहरूको कार्यान्वयन प्रक्रिया र समयसीमा स्पष्ट रूपमा परिभाषित गर्नुहोस्। कार्यान्वयन पछि सुधारको प्रगति र परिणामहरूलाई ट्र्याक गर्नुहोस्।

४. सफलता मापन:
सुझाव कार्यान्वयन पछि के कस्ता सकारात्मक परिवर्तनहरू भएको छ, त्यसको मापन गर्न मेट्रिक्सको प्रयोग गर्नुहोस्।

५. फिडब्याक सङ्कलन गर्नु:
कर्मचारी र अन्य सरोकारवालाहरूबाट फिडब्याक संकलन गर्नुहोस्।

६. दस्तावेजीकरण:
सबै प्रक्रिया, मापन र परिणामहरूलाई दस्तावेज गर्नुहोस्।

७. रिपोर्ट तयार गर्नु:
सुझावको प्रभाव र कार्यान्वयनका परिणामहरूको एक विस्तृत रिपोर्ट तयार गर्नुहोस्।

८. निरन्तर सुधार:
सुझावको प्रभावलाई नियमित रूपमा समीक्षा गर्नुहोस् र आवश्यक परेमा सुधारका लागि योजना बनाउनुहोस्।
}

\subsection{Translation}

\sidebyside{User}{%
Translate the following English sentence into Nepali: Now both have started treating the other side as a great enemy.
}{Assistant}{\begin{nepali}%
अहिले भने दुवैले अर्को पक्षलाई ठूलो शत्रु ठानेर व्यवहार गर्न थालेका छन् ।
\end{nepali}}
\sidebyside{User}{%
Translate the following English sentence into Nepali: Britain's Jeffrey James or Coffee Annan's messenger Tamrat Samul - all are likely to establish peace in Nepal only under democratic system.
}{Assistant}{\begin{nepali}%
बेलायतका जेफरी जेम्स् होउन् या कोफी अन्नानका दूत टाम्राट साम्यूल – सबै नै लोकतान्त्रिक पद्धतिअन्तर्गत मात्रै नेपालमा शान्ति स्थापना हुने सम्भावना देख्न थालेका छन् ।
\end{nepali}}

\section{Training Dynamics}
\label{app:training}

\subsection{Gradient Norms Across Depth During Continual Pretraining}
\label{app:gradients_eval}

\begin{figure}[!htbp]
    \centering
    \includegraphics[width=\linewidth]{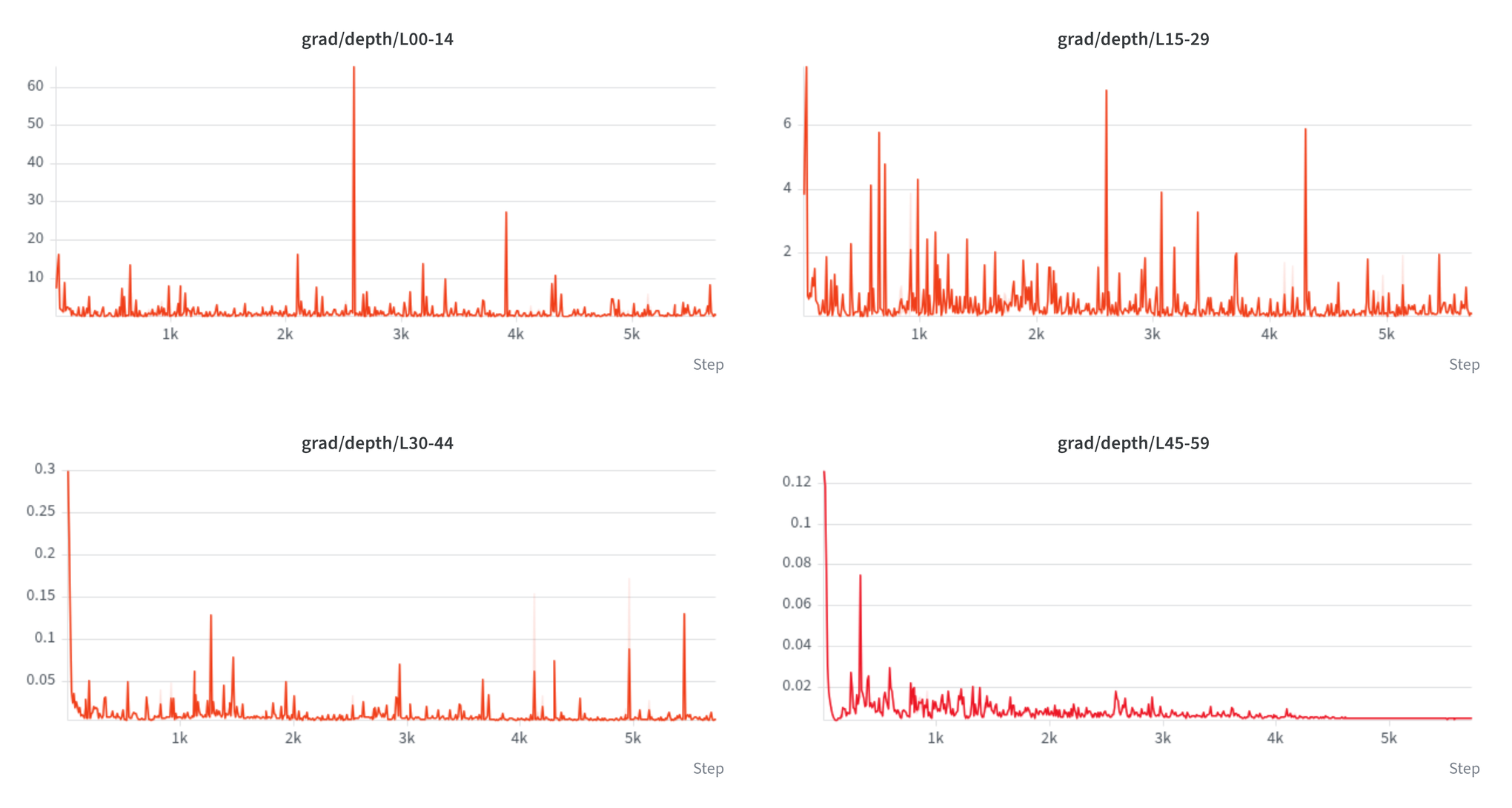}
    \caption{Gradient norm evolution by transformer depth during CPT of Gemma-4-31B. Each panel shows the gradient norm of a contiguous 15-layer block against training step: L00--14 (shallowest) through L45--59 (deepest). Each panel uses its own $y$-axis scale.}
    \label{fig:gradients_evals}
\end{figure}

Gradient norms decrease sharply with depth: the shallowest block (L00--14) sustains norms on the order of $10^0$--$10^1$ throughout training, while the deepest block (L45--59) settles near $10^{-2}$ within the first few hundred steps. All four blocks show the same qualitative pattern: a large initial transient, rapid decay, and a stable noisy floor punctuated by intermittent spikes, but the absolute magnitude and spike amplitude both shrink by roughly two to three orders of magnitude from shallow to deep layers. The deepest block also shows the least spiking activity in the later stage of training, indicating those layers have largely stabilized while shallower layers continue to receive comparatively larger and noisier updates (Figure~\ref{fig:gradients_evals}). Because the adapters at all depths continue to receive non-zero gradients throughout training, this supports applying LoRA to every transformer block rather than only to a subset of layers.

\subsection{Instruction-Tuning Dynamics Across LoRA Ranks}
\label{sec:training-dynamics}

\begin{figure}[!htbp]
  \centering
  \includegraphics[width=0.96\linewidth]{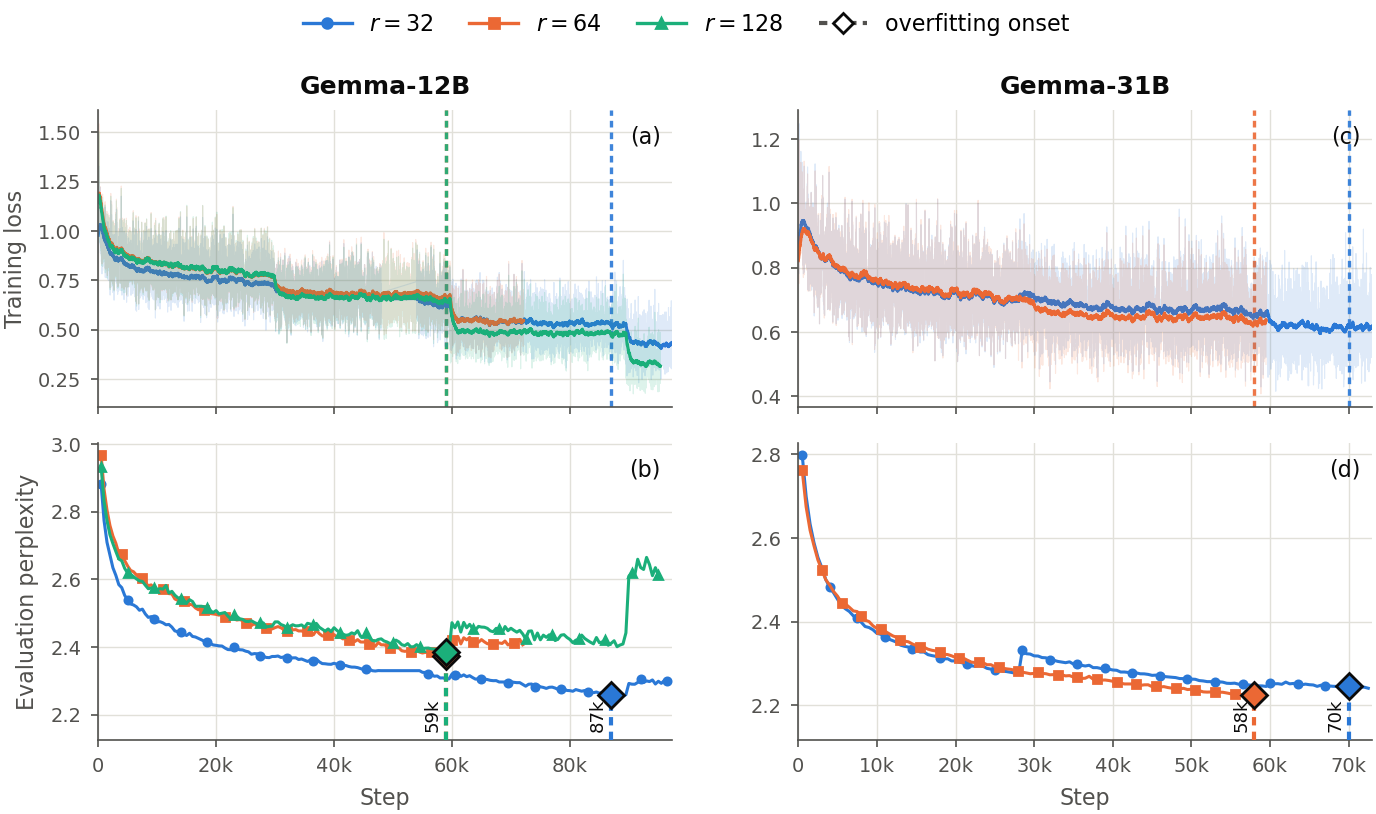}
  \caption{Instruction tuning of Warnan-Lite (12B, left; $r \in \{32, 64, 128\}$) and
  Warnan-Large (31B, right; $r \in \{32, 64\}$). Top: training loss (raw values shaded,
  smoothed curves solid). Bottom: validation perplexity. Diamonds and dashed lines mark
  the step with the lowest validation perplexity, after which each run starts to
  overfit: 59K ($r{=}64,128$) and 87K ($r{=}32$) for 12B, and 58K ($r{=}64$) and 70K
  ($r{=}32$) for 31B.}
  \label{fig:training-curves}
\end{figure}

Figure~\ref{fig:training-curves} shows the training loss and validation perplexity of
the instruction-tuning runs for each LoRA rank. All runs use the same data and
hyperparameters (Table~\ref{tab:hyperparams_IF}) and differ only in the rank. 

\textbf{Training loss:} For both model sizes, the training loss falls quickly during
the first few thousand steps and then decreases slowly. For 12B, it drops sharply at
about 30K, 59K and 88K steps, which coincide with epoch boundaries, where the model
begins another pass over the training data. All three ranks follow nearly the same
curve during the first two epochs. In the third epoch, higher ranks reach lower
training loss, with $r{=}128$ falling from about 0.5 to about 0.3. Since this decrease
is not matched by lower validation perplexity, it indicates memorization of the
training data rather than better generalization. For 31B, the curves of $r{=}32$ and
$r{=}64$ overlap throughout, with $r{=}64$ marginally lower.

\textbf{Validation perplexity: } Validation perplexity first decreases smoothly, from
about 2.9 to 2.4 for 12B and from about 2.8 to 2.25 for 31B. For 12B, the ranks then
diverge: $r{=}128$ reaches its minimum at 59K steps, at the end of the second epoch,
and rises afterwards, sharply at about 90K steps (to about 2.6), a clear sign of
overfitting; $r{=}64$ plateaus between 2.40 and 2.42; and $r{=}32$ keeps improving the
longest, reaching the lowest perplexity (about 2.26) at 87K steps. A lower rank thus
delays overfitting for the smaller model. For 31B, the two ranks remain within about
0.02 of each other, with $r{=}64$ reaching its minimum at 58K steps and $r{=}32$ at
70K steps.

\textbf{Checkpoint selection:} For each run, we use the checkpoint with the lowest
validation perplexity, taken just before overfitting begins, rather than the final
checkpoint. The models reported in the main text, Warnan-Lite ($r{=}32$) and
Warnan-Large ($r{=}64$), therefore use the checkpoints at 87K and 58K steps, which
correspond to roughly three and two epochs of training, respectively. Overall, higher
ranks fit the training data faster and begin to overfit earlier, while the differences
in the best validation perplexity between ranks remain small.

\section{Instruction-Tuning Evaluation Details}
\label{app:it-ranks}

\subsection{Evaluation Metrics}
\label{sec:it-metrics}

\paragraph{Reference-based metrics.}
We report chrF++~\citep{popovic2017chrf}, a character $n$-gram F-score
augmented with word unigrams and bigrams, which is more robust than
word-level metrics for morphologically rich languages such as Nepali. For
translation we additionally report BLEU~\citep{papineni2002bleu}. For question
answering we additionally report token-level F1, and for both
question answering and summarization we report BERTScore-F1~\citep{zhang2020bertscore}, computed with xlm-roberta-large as the encoder, which matches candidate and reference tokens by the cosine similarity of contextual embeddings and
therefore credits paraphrases that $n$-gram metrics penalize.

\paragraph{LLM-as-a-judge.}
We additionally score each output with GPT-4o~\citep{openai2024gpt4o} on a 1--5 scale along
task-specific dimensions, following the LLM-as-a-judge paradigm~\citep{zheng2023judging}: faithfulness, coverage, conciseness, and fluency for summarization; correctness, completeness,
relevance, and fluency for question answering; and accuracy, completeness,
fluency, and terminology for translation. The \emph{Overall} score is the mean
of the four dimension scores. The prompts used for summarization, QA, and translation are shown in
Appendix~\ref{app:llm_judge}.

\subsection{Results Across LoRA Ranks}
\label{app:it-rank-results}

\begin{table}[!htbp]
\centering
\caption{Instruction-tuned Warnan models across LoRA ranks on the test set of Nepali tasks. $^\dagger$ marks the configuration reported in the main text
(Table~\ref{tab:it-main}). Higher is better for all metrics; judge scores (GPT-4o)
are on a 1--5 scale and \emph{Overall} is their mean. Best value per column within
each task in \textbf{bold}.}
\label{tab:it-ranks}
\small
\setlength{\tabcolsep}{3pt}
\renewcommand{\arraystretch}{1.1}

\begin{tabular*}{\textwidth}{@{\extracolsep{\fill}}lc*{7}{c}@{}}
\toprule
\multicolumn{9}{c}{\textbf{Summarization}} \\
\midrule
\textbf{Model} & \textbf{$r$} & \textbf{chrF++} & \textbf{BERTScore} & \textbf{Faith.} & \textbf{Cover.} & \textbf{Concise.} & \textbf{Fluency} & \textbf{Overall} \\
\midrule
Warnan-Lite  & 32$^\dagger$  & 46.38 & 85.03 & 4.63 & 4.08 & 3.33 & 3.94 & 4.00 \\
Warnan-Lite  & 64  & 47.74 & 85.67 & 4.71 & 4.09 & 3.47 & 4.39 & 4.17 \\
Warnan-Lite  & 128 & 46.38 &  83.60 & 4.41 & 4.15 & 3.13 & 4.12 & 3.95 \\
\midrule
Warnan-Large & 32  & 47.69 & 82.70 & 4.89 & \textbf{4.24} & \textbf{4.85} & \textbf{4.97} & \textbf{4.74} \\
Warnan-Large & 64$^\dagger$  & \textbf{48.32} & \textbf{88.86} & \textbf{4.92} & 4.14 & 4.66 & 4.95 & 4.67 \\
\bottomrule
\end{tabular*}

\vspace{8pt}

\begin{tabular*}{\textwidth}{@{\extracolsep{\fill}}lc*{8}{c}@{}}
\toprule
\multicolumn{10}{c}{\textbf{Question Answering}} \\
\midrule
\textbf{Model} & \textbf{$r$} & \textbf{F1} & \textbf{chrF++} & \textbf{BERTScore} & \textbf{Corr.} & \textbf{Compl.} & \textbf{Relev.} & \textbf{Fluency} & \textbf{Overall} \\
\midrule
Warnan-Lite  & 32$^\dagger$  & 16.96 & 31.14 & \textbf{84.24} & 3.51 & 3.23 & 3.25 & 3.48 & 3.37 \\
Warnan-Lite  & 64  & 16.01 & 30.12 & 84.00 & 3.33 & 3.00 & 2.93 & 3.25 & 3.13 \\
Warnan-Lite  & 128 & 15.60 & 29.20 & 83.20 & 3.21 & 3.10 & 2.55 & 3.10 & 2.99 \\
\midrule
Warnan-Large & 32  & 15.40 & 30.10 & 83.15 & 3.71 & 3.28 & \textbf{3.84} & 3.98 & 3.70 \\
Warnan-Large & 64$^\dagger$  & \textbf{17.04} & \textbf{31.59} & 83.82 & \textbf{3.76} & \textbf{3.32} & 3.83 & \textbf{4.07} & \textbf{3.74} \\
\bottomrule
\end{tabular*}

\vspace{8pt}

\begin{tabular*}{\textwidth}{@{\extracolsep{\fill}}lc*{7}{c}@{}}
\toprule
\multicolumn{9}{c}{\textbf{Translation (English$\rightarrow$Nepali)}} \\
\midrule
\textbf{Model} & \textbf{$r$} & \textbf{chrF++} & \textbf{BLEU} & \textbf{Acc.} & \textbf{Compl.} & \textbf{Fluency} & \textbf{Termin.} & \textbf{Overall} \\
\midrule
Warnan-Lite  & 32$^\dagger$  & 19.15 & 1.43 & 4.01 & 2.50 & 3.91 & 4.21 & 3.66 \\
Warnan-Lite  & 64  & 21.64 & \textbf{1.90} & 3.48 & 1.43 & 3.08 & 4.01 & 3.00 \\
Warnan-Lite  & 128 &  21.10 & 1.21 & 3.26 & 1.37 & 2.80 & 3.93 & 2.84 \\
\midrule
Warnan-Large & 32  & 18.60 & 1.26 & 4.27 & 4.12 & 4.43 & 4.48 & 4.33 \\
Warnan-Large & 64$^\dagger$  & \textbf{22.01} & 1.65 & \textbf{4.33} & \textbf{4.13} & \textbf{4.55} & \textbf{4.65} & \textbf{4.42} \\
\bottomrule
\end{tabular*}
\end{table}

Table~\ref{tab:it-ranks} reports the instruction-tuned Warnan models for all LoRA
ranks ($r \in \{32, 64, 128\}$ for Warnan-Lite and $r \in \{32, 64\}$ for
Warnan-Large); the configurations used in the main text (Table~\ref{tab:it-main}),
selected by validation perplexity, are marked with $^\dagger$. For Warnan-Lite, the
effect of the rank depends on the task: $r{=}64$ produces the best summaries (judge
Overall 4.17 vs.\ 4.00 for $r{=}32$), whereas $r{=}32$ is best on every
question-answering metric, with the judge Overall decreasing steadily from 3.37 to 2.99
as the rank increases. Translation shows a clear divergence between automatic metrics
and judged quality: higher ranks improve chrF++ by about 2 points but reduce the judge
Overall from 3.66 to below 3.0, mainly due to incomplete and less fluent translations,
which indicates that surface-overlap metrics do not penalize omitted content. Averaged
over the three tasks, $r{=}32$ obtains the highest judge Overall (3.68, vs.\ 3.43 and
3.26 for $r{=}64$ and $r{=}128$), suggesting that lower-capacity adapters generalize
better for the smaller model. For Warnan-Large, the two ranks perform very similarly:
$r{=}64$ is better on question answering and translation, while $r{=}32$ receives
slightly higher judge scores on summarization, and their task-averaged judge Overall
differs by only 0.02 (4.28 vs.\ 4.26). The LoRA rank therefore has a much larger effect
on the 12B model, where the task-averaged judge Overall varies by 0.42 across ranks,
than on the 31B model.

\subsection{Human Evaluation}
\label{app:human-eval}

To validate the LLM-as-a-judge results from a human perspective, 20 native Nepali
speakers rated outputs of Warnan-Lite and Warnan-Large on 100 randomly sampled test
items per task (300 in total). Annotators used the same dimensions and 1--5 scale as
the GPT-4o judge. Table~\ref{tab:human-eval} shows that human ratings are high
across all tasks, confirming that the outputs are acceptable and usable for native
speakers.

\begin{table}[!htbp]
\centering
\caption{Human evaluation of the instruction-tuned Warnan models (1--5 scale;
higher is better). \emph{Overall} is the mean of the four dimensions.}
\label{tab:human-eval}
\small
\begin{tabular}{llcc}
\toprule
\textbf{Task} & \textbf{Dimension} & \textbf{Warnan-Lite} & \textbf{Warnan-Large} \\
\midrule
{Summarization}
 & Faithfulness & 4.52 & 4.91 \\
 & Coverage     & 4.20 & 4.63 \\
 & Conciseness  & 4.05 & 4.78 \\
 & Fluency      & 4.21 & 4.84 \\
 & \textbf{Overall} & \textbf{4.25} & \textbf{4.79} \\
\midrule
{Question answering}
 & Correctness  & 3.55 & 4.12 \\
 & Completeness & 3.83 & 3.68 \\
 & Relevance    & 3.90 & 4.08 \\
 & Fluency      & 3.95 & 4.40 \\
 & \textbf{Overall} & \textbf{3.81} & \textbf{4.07} \\
\midrule
{Translation (En$\rightarrow$Ne)}
 & Accuracy     & 4.80 & 4.35 \\
 & Completeness & 4.20 & 4.44 \\
 & Fluency      & 4.42 & 4.52 \\
 & Terminology  & 4.80 & 4.83 \\
 & \textbf{Overall} & \textbf{4.56} & \textbf{4.54} \\
\bottomrule
\end{tabular}
\end{table}

Human and GPT-4o ratings agree closely for Warnan-Large, but humans are
considerably more lenient for Warnan-Lite translation (4.56 vs.\ 3.66 Overall).
One likely reason is that many English terms can be rendered in Nepali either by
transliteration into Devanagari (e.g.\ \emph{school} $\rightarrow$
{\nepalifont स्कुल}) or by a native Nepali word ({\nepalifont विद्यालय}). Since
English words and code-mixing are common in everyday Nepali~\citep{sapkota2026lipimix},
native speakers accept both forms, whereas the judge, which compares each output
with a single reference, appears to favor the translated form. In addition, the
judge applies the completeness criterion, which penalizes any extra text after the
translation, more strictly than human annotators (2.50 vs.\ 4.20). Absolute judge
scores for Nepali translation should therefore be read as conservative.

\subsection{LLM-as-a-Judge Prompts}
\label{app:llm_judge}

We used GPT-4o~\citep{openai2024gpt4o}, as a pointwise judge with temperature 0 and JSON output
mode. Each candidate is scored independently and blind to the model that produced it, on four
task-specific criteria (1--5); the \emph{Overall} score is their mean. All 3K test items of each
task are judged for every model. Each request consists of a system
message containing the task rubric (Figures~\ref{fig:judge-prompt-summ}--\ref{fig:judge-prompt-mt})
followed by a user message of the form
\texttt{<SOURCE LABEL>:} \{source\}, \texttt{REFERENCE:} \{reference\},
\texttt{CANDIDATE:} \{candidate\}, where the source label is \texttt{ORIGINAL ARTICLE},
\texttt{QUESTION} or \texttt{ENGLISH SOURCE}, respectively.

\begin{figure}[p]
\centering
\setlength{\abovecaptionskip}{3pt}
\setlength{\belowcaptionskip}{0pt}

\begin{promptbox}{Judge prompt (summarization)}
\footnotesize
You are evaluating a Nepali summarization system.
You are given the ORIGINAL ARTICLE, a REFERENCE summary written by a human, and the CANDIDATE summary.
Score the CANDIDATE from 1 (very poor) to 5 (excellent) on each criterion:
\begin{itemize}
    \setlength{\topsep}{1pt}\setlength{\itemsep}{0pt}\setlength{\parsep}{0pt}
    \item \textbf{faithfulness}: every statement is supported by the article; no invented or contradicted facts.
    \item \textbf{coverage}: it contains the key information of the article (use the reference as a hint of what matters).
    \item \textbf{conciseness}: short and to the point, no repetition, no filler, no text beyond the summary.
    \item \textbf{fluency}: grammatical, natural Nepali.
\end{itemize}
Be strict and consistent; use the full 1--5 range. Reply with ONLY a JSON object:\\
\texttt{\{"faithfulness": <int>, "coverage": <int>, "conciseness": <int>, "fluency": <int>, "reason": "<one short sentence>"\}}\\[2pt]
\textbf{ORIGINAL ARTICLE:} \texttt{\{article\}},
\textbf{REFERENCE:} \texttt{\{reference\}},
\textbf{CANDIDATE:} \texttt{\{candidate\}}
\end{promptbox}
\caption{GPT-4o judge prompt for summarization.}
\label{fig:judge-prompt-summ}

\vspace{6pt}

\begin{promptbox}{Judge prompt (question answering)}
\footnotesize
You are evaluating a Nepali question-answering assistant.
You are given the QUESTION, a REFERENCE answer and the CANDIDATE answer. The reference is NOT always
correct or complete; judge the candidate on its own merits and use the reference only as a hint.
Score the CANDIDATE from 1 (very poor) to 5 (excellent) on each criterion:
\begin{itemize}
    \setlength{\topsep}{1pt}\setlength{\itemsep}{0pt}\setlength{\parsep}{0pt}
    \item \textbf{correctness}: the content is factually right and does not hallucinate.
    \item \textbf{completeness}: it fully answers what was asked, at a sensible level of detail.
    \item \textbf{relevance}: it stays on the question; no off-topic text, repetition or text after the answer.
    \item \textbf{fluency}: grammatical, natural Nepali.
\end{itemize}
Be strict and consistent; use the full 1--5 range. Reply with ONLY a JSON object:\\
\texttt{\{"correctness": <int>, "completeness": <int>, "relevance": <int>, "fluency": <int>, "reason": "<one short sentence>"\}}\\[2pt]
\textbf{QUESTION:} \texttt{\{question\}},
\textbf{REFERENCE:} \texttt{\{reference\}},
\textbf{CANDIDATE:} \texttt{\{candidate\}}
\end{promptbox}
\caption{GPT-4o judge prompt for question answering.}
\label{fig:judge-prompt-qa}

\vspace{6pt}

\begin{promptbox}{Judge prompt (English$\rightarrow$Nepali translation)}
\footnotesize
You are evaluating an English-to-Nepali translation system.
You are given the ENGLISH SOURCE, a REFERENCE translation (human, may contain typos or be loose) and
the CANDIDATE translation.
Score the CANDIDATE from 1 (very poor) to 5 (excellent) on each criterion:
\begin{itemize}
    \setlength{\topsep}{1pt}\setlength{\itemsep}{0pt}\setlength{\parsep}{0pt}
    \item \textbf{accuracy}: the meaning of the source is conveyed correctly (the reference is only a hint, not the only valid answer).
    \item \textbf{completeness}: nothing from the source is omitted and nothing is added; no extra text after the translation.
    \item \textbf{fluency}: grammatical, natural Nepali, in Devanagari script.
    \item \textbf{terminology}: names, numbers, dates, legal/technical terms are translated or transliterated correctly.
\end{itemize}
Be strict and consistent; use the full 1--5 range. Reply with ONLY a JSON object:\\
\texttt{\{"accuracy": <int>, "completeness": <int>, "fluency": <int>, "terminology": <int>, "reason": "<one short sentence>"\}}\\[2pt]
\textbf{ENGLISH SOURCE:} \texttt{\{source\}},
\textbf{REFERENCE:} \texttt{\{reference\}},
\textbf{CANDIDATE:} \texttt{\{candidate\}}
\end{promptbox}
\caption{GPT-4o judge prompt for English-to-Nepali translation.}
\label{fig:judge-prompt-mt}
\end{figure}

\section{Quantization Details}
\label{app:quant}

Both deployed models were quantized from a single merged BF16 checkpoint, built in three steps
with \texttt{PEFT}~\citep{mangrulkar2022peft}: (i)~the continual-pretraining LoRA adapter
(rank 32 for Warnan-Lite-Base, rank 64 for Warnan-Large-Base; all attention and MLP
projections) is merged into the Gemma-4 base weights; (ii)~the instruction-tuning LoRA adapter
(rank 32 for Warnan-Lite, rank 64 for Warnan-Large), trained on top of the merged CPT model, is
merged on top; and (iii)~the model is saved with the instruction-tuning tokenizer and chat
template. Since the instruction-tuning adapter also fully fine-tunes the token embeddings and
the output projection, we verified after merging that these tensors match those stored in the
adapter. Both schemes below were applied with LLM Compressor~\citep{llmcompressor2024} and
saved in the \texttt{compressed-tensors} format. In both cases, all \texttt{Linear} layers of
the transformer blocks are quantized, while the language modeling head, the token embeddings,
and the vision and audio components (vision tower, multimodal projector, embedding
projections) are kept in BF16.

\subsection{Dynamic FP8}
We apply the \texttt{FP8\_DYNAMIC} scheme: weights are quantized to FP8 (E4M3) with
per-channel scales, and activations are quantized dynamically per token at inference time.
Since all scales are computed from the weights or on the fly, the scheme is calibration-free
and one-shot, and requires no training or data.

\subsection{GPTQ INT4}
GPTQ~\citep{frantar2023gptq} quantizes weights to 4-bit integers layer by layer, updating
the remaining weights to compensate for the quantization error using second-order
information estimated from calibration activations; it therefore requires representative
text. We use the \texttt{W4A16} scheme (4-bit weights, 16-bit activations) with symmetric
integer quantization, group size 128, and a Hessian dampening fraction of 0.01. Keeping
activations in 16-bit precision means that W4A16 mainly reduces memory, making it suitable
for GPUs with limited memory.

\newpage

\section{Qualitative Response Examples}
\label{app:qualitative}

The following examples illustrate responses generated by Warnan-Lite, the
instruction-tuned 12B model. They cover factual knowledge, cultural understanding,
instruction following, and generation in Nepali.

\appneedspace{14\baselineskip}
\nepaliinstruction{Factual Knowledge}{
नेपालको राजधानी कहाँ हो?
}{
नेपालको राजधानी काठमाडौँ हो।
}

\appneedspace{10\baselineskip}
\nepaliinstruction{Cultural Knowledge}{
दसैं चाडको महत्त्व के हो, छोटकरीमा बताउनुहोस्।
}{
दशैं चाडको महत्त्व निम्नानुसार छ:

१. धार्मिक महत्त्व: दशैं हिन्दू धर्ममा दुर्गा देवीको पूजा गरेर मनाइने चाड हो। यसले देवीको शक्ति र आशीर्वादको प्रतीकको रूपमा मानिन्छ।

२. पारिवारिक एकता: दशैं चाडले परिवारका सदस्यहरूलाई एकै ठाउँमा भेला गराउँछ। यसले पारिवारिक सम्बन्धलाई सुदृढ बनाउँछ।

३. सामाजिक र सांस्कृतिक महत्त्व: दशैंले नेपाली समाजमा सांस्कृतिक र परम्परागत मूल्यहरूको संरक्षण गर्न मद्दत गर्छ। यसले विभिन्न जाति र समुदायका मानिसहरूलाई एकै ठाउँमा ल्याउँछ।
}

\appneedspace{10\baselineskip}
\nepaliinstruction{Cultural and Social Reasoning}{
तिमी आफन्तको घरमा खाना खाँदै छौ। काँक्रोको अचार एकदम पिरो छ। चलन अनुसार तिमीले के गर्छौ?
}{
आफन्तको घरमा खाना खाँदै गर्दा काँक्रोको अचार एकदम पिरो भएमा, शिष्टाचार र चलन अनुसार निम्न कुराहरू गर्न सकिन्छ: यदि तिमीलाई साँच्चै पिरो भएको छ भने, तिमीले ''यो अचार एकदमै पिरो छ'' भन्न सक्छौ। पिरोपन कम गर्नका लागि पानी पिउनु वा खानामा दही, सलाद वा रोटीको मात्रा अलि बढी खानु उत्तम हुन्छ। अन्त्यमा, तिमीले ''यति पिरो अचार पनि एकदमै स्वादिलो छ'' भनी प्रशंसा गर्न सक्छौ।
यसरी तिमीले चलन र व्यवहार दुवैलाई मिलाएर कुरा गर्न सक्छौ।
}

\appneedspace{10\baselineskip}
\nepaliinstruction{Generation}{
नेपाली खानाको बारेमा तीन वाक्यमा लेख्नुहोस्।
}{
नेपाली खाना नेपाली संस्कृति र परम्पराको एक महत्वपूर्ण हिस्सा हो। नेपाली खानामा विभिन्न प्रकारका परिकारहरू समावेश छन्, जस्तै दाल, भात, तरकारी, मासु, र रोटी। नेपाली खानाले नेपाली जनताको जीवनशैली र संस्कृतिलाई प्रतिबिम्बित गर्दछ।

नेपाली खानामा प्रयोग हुने सामग्रीहरूमा स्थानीय उत्पादनहरू समावेश छन्, जस्तै धान, गहुँ, मकै, र तरकारीहरू। नेपाली खानामा प्रयोग हुने मसलाहरूमा अदुवा, लसुन, खुर्सानी, र धनिया समावेश छन्। नेपाली खानामा प्रयोग हुने मसलाहरूले खानालाई स्वाद र सुगन्ध प्रदान गर्दछन्।
}

\appneedspace{10\baselineskip}
\nepaliinstruction{Idiomatic Knowledge}{
मलाई नेपाली उखान वा टुक्का एउटा उदाहरण सहित बताउनुहोस्।
}{
नेपाली उखान: ''जसले राम्रो काम गर्छ, उसैले राम्रो फल पाउँछ।''
उदाहरण: यदि तपाईंले मेहनत र इमानदारीका साथ काम गर्नुभयो भने, तपाईंले सफलता र सम्मान प्राप्त गर्नुहुनेछ। यो उखानले परिश्रम र इमानदारीको महत्त्वलाई दर्शाउँछ।

टुक्का:''काम गर्नेलाई फल, नजानेलाई खल्लो।''

यो टुक्काले काम गर्नेलाई सफलता र नजानेलाई कठिनाइको कुरा गर्छ। यी दुवै उदाहरणले नेपाली संस्कृति र सोचाइको प्रतिनिधित्व गर्छन्।
}

\section{Multi-Turn Conversation Evaluation}
\label{app:multiturn}

\newtcolorbox{mtuser}{%
  enhanced,
  colback=userBack, colframe=userFrame,
  boxrule=0.5pt, arc=4pt,
  width=0.86\linewidth, enlarge left by=0.14\linewidth,
  left=7pt, right=7pt, top=2pt, bottom=3pt,
  fontupper=\small,
  title={User}, detach title,
  fonttitle=\bfseries\footnotesize, coltitle=userFrame,
  before upper={\tcbtitle\par\smallskip}}

\newtcolorbox{mtbot}{%
  enhanced,
  colback=assistantBack, colframe=assistantFrame,
  boxrule=0.5pt, arc=4pt,
  width=0.86\linewidth,
  left=7pt, right=7pt, top=2pt, bottom=3pt,
  fontupper=\small,
  title={Warnan}, detach title,
  fonttitle=\bfseries\footnotesize, coltitle=assistantFrame,
  before upper={\tcbtitle\par\smallskip}}

This appendix complements Section~\ref{sec:multiturn}, which describes the evaluation
setup; \emph{Overall} is the mean of the four judge criteria.
Tables~\ref{tab:multiturn-warnan} and~\ref{tab:multiturn-base} report per-category
results for Warnan-Large and Gemma-4-31B-IT, and three example conversations from
Warnan-Large are shown below. The examples show that the model correctly resolves
pronouns and references to earlier turns but, as in the single-turn setting, does not
always follow length constraints: in Conversation~2, the final summary has three
sentences although five were requested.

As shown in Tables~\ref{tab:multiturn-warnan} and~\ref{tab:multiturn-base},
Warnan-Large achieves an average Overall score of 4.32 (95\% CI [4.18, 4.46]), compared
with 4.15 ([4.04, 4.26]) for Gemma-4-31B-IT. In a paired comparison, the Overall
difference is $+0.17$ (95\% CI [+0.08, +0.26]; Wilcoxon $p<10^{-4}$): Warnan-Large scores
higher on 95 conversations, ties on 73, and is lower on 32, and the share of
conversations with Overall $\geq 4.5$ rises from 45.0\% to 66.5\%. The shaded rows of
Table~\ref{tab:multiturn-base} show that the gain is largest and significant for fluency
and terminology ($+0.21$ each), smaller for accuracy ($+0.14$), and not significant for
completeness ($+0.11$), which remains the weakest criterion for both models. Across
categories, Warnan-Large improves most in tourism \& travel ($+0.53$), world knowledge
($+0.44$), and economy \& business ($+0.38$), whereas it is slightly behind
Gemma-4-31B-IT in technology and education ($-0.17$ each) and writing \& creative
($-0.07$). Most of Warnan-Large's low-scoring conversations (18 of 200 below 2.5) are
caused by degenerate replies, such as empty enumerations or repeated text, and
Gemma-4-31B-IT also scores below 2.5 on 12 of them, which suggests that these failures
are inherited from the base model. Overall, Warnan-Large retains the multi-turn ability
of Gemma-4-31B-IT while improving the fluency and terminology of its Nepali responses.

\begin{instructionbox}{Conversation 1}
\begin{mtuser}
\begin{nepali}नेपालको सबैभन्दा अग्लो हिमाल सगरमाथाको बारेमा छोटकरीमा बताऊ।\end{nepali}
\end{mtuser}

\begin{mtbot}
\begin{nepali}
सगरमाथा विश्वको सबैभन्दा अग्लो हिमाल हो, जसको उचाइ ८,८४८.८६ मिटर छ।
यो हिमाल नेपालको पूर्वी भागमा अवस्थित छ र यसलाई “माउन्ट एभरेस्ट” पनि भनिन्छ।
सगरमाथाको पहिलो सफल आरोहण सन् १९५३ मा सर एडमन्ड हिलारी र तेनजिङ नोर्गेले गरेका थिए।
यो हिमाल पर्वतारोहीहरूका लागि अत्यन्तै महत्त्वपूर्ण र चुनौतीपूर्ण गन्तव्य मानिन्छ।
सगरमाथाको वरिपरि सगरमाथा राष्ट्रिय निकुञ्ज फैलिएको छ, जहाँ विभिन्न वन्यजन्तु र जैविक विविधता पाइन्छ।
यो हिमालले नेपालको पर्यटन र पहिचानमा ठूलो योगदान पुर्‍याएको छ।
\end{nepali}
\end{mtbot}

\begin{mtuser}
\begin{nepali}यो कुन जिल्लामा पर्छ?\end{nepali}
\end{mtuser}

\begin{mtbot}
\begin{nepali}सगरमाथा सोलुखुम्बु जिल्लामा पर्छ।\end{nepali}
\end{mtbot}

\begin{mtuser}
\begin{nepali}यसको उचाइ कति छ?\end{nepali}
\end{mtuser}

\begin{mtbot}
\begin{nepali}सगरमाथाको उचाइ ८,८४८.८६ मिटर छ।\end{nepali}
\end{mtbot}

\begin{mtuser}
\begin{nepali}यसको बारेमा पहिले दिएको जानकारीलाई एउटा छोटो अनुच्छेदमा लेख।\end{nepali}
\end{mtuser}

\begin{mtbot}
\begin{nepali}
सगरमाथा विश्वको सबैभन्दा अग्लो हिमाल हो, जसको उचाइ ८,८४८.८६ मिटर छ। यो हिमाल नेपालको सोलुखुम्बु जिल्लामा अवस्थित छ र यसलाई “माउन्ट एभरेस्ट” पनि भनिन्छ। सगरमाथाको पहिलो सफल आरोहण सन् १९५३ मा सर एडमन्ड हिलारी र तेनजिङ नोर्गेले गरेका थिए। यो हिमाल पर्वतारोहीहरूका लागि अत्यन्तै महत्त्वपूर्ण र चुनौतीपूर्ण गन्तव्य मानिन्छ। सगरमाथाको वरिपरि सगरमाथा राष्ट्रिय निकुञ्ज फैलिएको छ, जहाँ विभिन्न वन्यजन्तु र जैविक विविधता पाइन्छ। यो हिमालले नेपालको पर्यटन र पहिचानमा ठूलो योगदान पुर्‍याएको छ।
\end{nepali}
\end{mtbot}

\end{instructionbox}

\begin{instructionbox}{Conversation 2}

\begin{mtuser}
\begin{nepali}कृत्रिम बुद्धिमत्ता भनेको के हो?\end{nepali}
\end{mtuser}

\begin{mtbot}
\begin{nepali}
कृत्रिम बुद्धिमत्ता (एआई) भनेको कम्प्युटर प्रणालीहरूले मानव बुद्धिमत्ताको नक्कल गर्ने क्षमता हो। यसमा मेसिन लर्निङ, प्राकृतिक भाषा प्रशोधन, र कम्प्युटर भिजन जस्ता प्रविधिहरू समावेश छन्।

कृत्रिम बुद्धिमत्ताले ठूलो मात्रामा डाटा प्रशोधन गरेर र ढाँचा र सम्बन्धहरू पहिचान गरेर काम गर्छ। यसले मेसिनहरूलाई मानव हस्तक्षेप बिना नै निर्णय लिन र कार्यहरू गर्न सक्षम बनाउँछ।
\end{nepali}
\end{mtbot}

\begin{mtuser}
\begin{nepali}यसका दुईवटा मुख्य प्रयोगहरू बताऊ।\end{nepali}
\end{mtuser}

\begin{mtbot}
\begin{nepali}कृत्रिम बुद्धिमत्ताका दुई मुख्य प्रयोगहरूमा स्वास्थ्य सेवा र कृषि क्षेत्र छन्।\end{nepali}
\end{mtbot}

\begin{mtuser}
\begin{nepali}तीमध्ये स्वास्थ्य क्षेत्रमा यसको प्रयोग कसरी हुन्छ?\end{nepali}
\end{mtuser}

\begin{mtbot}
\begin{nepali}कृत्रिम बुद्धिमत्ताले रोग पहिचान, मेडिकल रिपोर्ट विश्लेषण र उपचारमा डाक्टरलाई सहयोग गर्न सक्छ।\end{nepali}
\end{mtbot}

\begin{mtuser}
\begin{nepali}माथिका सबै जानकारीलाई पाँच वाक्यमा संक्षेप गर।\end{nepali}
\end{mtuser}

\begin{mtbot}
\begin{nepali}
कृत्रिम बुद्धिमत्ता भनेको कम्प्युटर प्रणालीले मानव बुद्धिमत्ताको नक्कल गरी विभिन्न कार्य गर्ने प्रविधि हो। यसको प्रयोग स्वास्थ्य सेवा र कृषि लगायतका क्षेत्रमा गरिन्छ। स्वास्थ्य क्षेत्रमा कृत्रिम बुद्धिमत्ता ले रोग पहिचान, मेडिकल रिपोर्ट विश्लेषण र उपचार प्रक्रियामा डाक्टरहरूलाई सहयोग गर्छ।
\end{nepali}
\end{mtbot}

\end{instructionbox}

\vspace{2pt}
\begin{instructionbox}{Conversation 3}

\begin{mtuser}
\begin{nepali}नेपालको शिक्षा प्रणालीका प्रमुख चुनौतीहरू के-के हुन्?\end{nepali}
\end{mtuser}

\begin{mtbot}
\begin{nepali}
नेपालको शिक्षा प्रणालीका प्रमुख चुनौतीहरूमा निम्न समावेश छन्:\\
१.\ विद्यालय तथा विश्वविद्यालयमा गुणस्तरीय शिक्षण र व्यावहारिक ज्ञानको अभाव,\\
२.\ ग्रामीण तथा दुर्गम क्षेत्रमा शिक्षाको पहुँच र अवसरको कमी,\\
३.\ पर्याप्त कक्षाकोठा, पुस्तकालय, प्रयोगशाला र प्रविधिको कमी ।
\end{nepali}
\end{mtbot}

\begin{mtuser}
\begin{nepali}तीमध्ये ग्रामीण क्षेत्रमा सबैभन्दा ठूलो चुनौती कुन हो?\end{nepali}
\end{mtuser}

\begin{mtbot}
\begin{nepali}
ग्रामीण क्षेत्रमा सबैभन्दा ठूलो चुनौती भनेको विद्यालयको पहुँच र भौतिक पूर्वाधारको अभाव हो।
धेरै गाउँमा विद्यालय टाढा हुन्छन्, बाटो नभएकाले बालबालिका हिँडेर जानुपर्छ।
शिक्षकको अभाव, पुराना भवन, बिजुली र इन्टरनेटको कमीले पठनपाठन कमजोर हुन्छ।
यसले गरिब र सीमान्तकृत परिवारका बालबालिका विद्यालय जानबाट वञ्चित हुन्छन्।
\end{nepali}
\end{mtbot}

\begin{mtuser}
\begin{nepali}यस समस्याको समाधानका लागि सरकारले के गर्न सक्छ?\end{nepali}
\end{mtuser}

\begin{mtbot}
\begin{nepali}
यस समस्याको समाधानका लागि सरकारले निम्न काम गर्न सक्छ:\\
१.\ शिक्षकहरूलाई नियमित तालिम दिने र शिक्षण विधिलाई व्यावहारिक बनाउने\\
२.\ ग्रामीण तथा दुर्गम क्षेत्रमा विद्यालय स्थापना गरी छात्रवृत्ति र निःशुल्क शिक्षाको व्यवस्था गर्ने\\
३.\ विद्यालयमा पुस्तकालय, प्रयोगशाला, कम्प्युटर र इन्टरनेटको व्यवस्था गर्ने
\end{nepali}
\end{mtbot}

\begin{mtuser}
\begin{nepali}के प्रविधिले यस समस्यालाई समाधान गर्न मद्दत गर्न सक्छ? कसरी?\end{nepali}
\end{mtuser}

\begin{mtbot}
\begin{nepali}
प्रविधिले नेपालको शिक्षा प्रणालीका चुनौतीहरू समाधान गर्न महत्त्वपूर्ण मद्दत गर्न सक्छ। इन्टरनेटमार्फत दुर्गम क्षेत्रका विद्यार्थीलाई पनि गुणस्तरीय शिक्षा प्रदान गर्न सकिन्छ, अनलाइन तालिममार्फत शिक्षकहरूको क्षमता र सीप विकास गर्न सकिन्छ।
\end{nepali}
\end{mtbot}

\end{instructionbox}

\begin{table}[p]
\centering
\footnotesize
\setlength{\tabcolsep}{6pt}
\renewcommand{\arraystretch}{0.95}
\setlength{\abovecaptionskip}{3pt}

\caption{Multi-turn LLM-as-a-judge scores (1--5) of Warnan-Large on 200 conversations,
by category (10 conversations each). Each conversation is judged as a whole by GPT-4o;
\emph{Overall} is the mean of the four criteria. The \emph{All} row gives the mean over
all 200 conversations with its 95\% bootstrap confidence interval (10{,}000 resamples,
stratified by category).}
\label{tab:multiturn-warnan}
\begin{tabular}{lccccc}
\toprule
\textbf{Category} & \textbf{Accuracy} & \textbf{Completeness} & \textbf{Fluency} & \textbf{Terminology} & \textbf{Overall} \\
\midrule
Geography              & 4.50 & 4.67 & 5.00 & 4.90 & 4.77 \\
History                & 4.23 & 3.60 & 4.80 & 4.70 & 4.33 \\
Culture \& festivals   & 4.30 & 4.10 & 4.60 & 4.33 & 4.33 \\
Language \& literature & 3.87 & 3.89 & 4.30 & 4.37 & 4.11 \\
Science                & 4.53 & 4.40 & 4.40 & 4.70 & 4.51 \\
Technology             & 4.40 & 3.90 & 4.50 & 4.43 & 4.31 \\
Health \& nutrition    & 4.37 & 4.10 & 4.30 & 4.60 & 4.34 \\
Education              & 4.20 & 4.27 & 4.10 & 4.03 & 4.15 \\
Agriculture            & 3.87 & 3.80 & 4.50 & 4.30 & 4.12 \\
Economy \& business    & 4.10 & 3.77 & 4.07 & 4.40 & 4.08 \\
Environment \& climate & 3.80 & 3.70 & 4.47 & 4.23 & 4.05 \\
Civics \& governance   & 4.40 & 3.83 & 4.70 & 4.63 & 4.39 \\
Sports                 & 3.60 & 3.40 & 3.80 & 4.10 & 3.73 \\
Tourism \& travel      & 4.80 & 4.40 & 4.60 & 4.80 & 4.65 \\
Daily life             & 3.90 & 3.70 & 3.90 & 3.93 & 3.86 \\
Personal finance       & 4.50 & 4.23 & 4.83 & 4.80 & 4.59 \\
Math \& logic          & 4.87 & 4.50 & 4.23 & 4.87 & 4.62 \\
Writing \& creative    & 4.07 & 3.67 & 4.20 & 4.20 & 4.03 \\
Social issues          & 4.85 & 4.30 & 5.00 & 5.00 & 4.79 \\
World knowledge        & 4.70 & 4.65 & 4.80 & 4.80 & 4.74 \\
\midrule
\textbf{All} & \textbf{4.29}{\scriptsize$\pm$0.16} & \textbf{4.04}{\scriptsize$\pm$0.18} & \textbf{4.45}{\scriptsize$\pm$0.14} & \textbf{4.51}{\scriptsize$\pm$0.12} & \textbf{4.32}{\scriptsize$\pm$0.14} \\
\bottomrule
\end{tabular}

\vspace{10pt}

\caption{Multi-turn LLM-as-a-judge scores (1--5) of the official instruction-tuned
Gemma-4-31B-IT on the same 200 conversations, with the same judging setup as
Table~\ref{tab:multiturn-warnan}. The shaded rows give the paired difference
Warnan-Large $-$ Gemma-4-31B-IT, computed per conversation, with its 95\% bootstrap
confidence interval (10{,}000 resamples over conversations, stratified by category);
$^{*}$ marks differences whose 95\% CI excludes zero.}
\label{tab:multiturn-base}
\begin{tabular}{lccccc}
\toprule
\textbf{Category} & \textbf{Accuracy} & \textbf{Completeness} & \textbf{Fluency} & \textbf{Terminology} & \textbf{Overall} \\
\midrule
Geography              & 4.40 & 4.27 & 4.60 & 4.50 & 4.44 \\
History                & 4.37 & 3.90 & 4.50 & 4.50 & 4.32 \\
Culture \& festivals   & 4.10 & 4.10 & 4.20 & 4.33 & 4.18 \\
Language \& literature & 4.07 & 3.97 & 4.20 & 4.17 & 4.10 \\
Science                & 4.43 & 4.40 & 4.10 & 4.20 & 4.28 \\
Technology             & 4.50 & 4.50 & 4.50 & 4.43 & 4.48 \\
Health \& nutrition    & 4.27 & 4.00 & 4.00 & 4.10 & 4.09 \\
Education              & 4.10 & 4.37 & 4.50 & 4.33 & 4.33 \\
Agriculture            & 3.97 & 3.80 & 4.00 & 4.00 & 3.94 \\
Economy \& business    & 3.70 & 3.37 & 3.77 & 4.00 & 3.71 \\
Environment \& climate & 3.60 & 3.70 & 4.27 & 4.03 & 3.90 \\
Civics \& governance   & 4.30 & 3.73 & 4.30 & 4.33 & 4.17 \\
Sports                 & 3.60 & 3.30 & 3.80 & 4.20 & 3.73 \\
Tourism \& travel      & 4.40 & 3.80 & 4.10 & 4.20 & 4.12 \\
Daily life             & 3.60 & 3.60 & 3.80 & 3.73 & 3.68 \\
Personal finance       & 4.30 & 4.03 & 4.63 & 4.50 & 4.37 \\
Math \& logic          & 4.67 & 4.30 & 4.03 & 4.67 & 4.42 \\
Writing \& creative    & 4.17 & 3.57 & 4.30 & 4.40 & 4.11 \\
Social issues          & 4.33 & 3.80 & 4.80 & 4.80 & 4.43 \\
World knowledge        & 4.20 & 4.20 & 4.40 & 4.40 & 4.30 \\
\midrule
\textbf{All} & \textbf{4.15}{\scriptsize$\pm$0.13} & \textbf{3.94}{\scriptsize$\pm$0.14} & \textbf{4.24}{\scriptsize$\pm$0.13} & \textbf{4.29}{\scriptsize$\pm$0.11} & \textbf{4.15}{\scriptsize$\pm$0.11} \\
\midrule
\rowcolor{gainblue}
\emph{$\Delta$ (Warnan $-$ Gemma)} & \emph{+0.14}$^{*}$ & \emph{+0.11} & \emph{+0.21}$^{*}$ & \emph{+0.21}$^{*}$ & \emph{+0.17}$^{*}$ \\
\rowcolor{gainblue}
\emph{95\% CI} & \scriptsize[+0.03, +0.25] & \scriptsize[$-$0.01, +0.22] & \scriptsize[+0.11, +0.32] & \scriptsize[+0.12, +0.30] & \scriptsize[+0.08, +0.26] \\
\bottomrule
\end{tabular}
\end{table}

\vspace{30 pt}

\end{document}